\documentclass[11pt]{article}

\usepackage[letterpaper,margin=1in]{geometry}
\usepackage{authblk}
\usepackage{fancyhdr}
\usepackage{natbib}
\usepackage{times}
\usepackage[utf8]{inputenc}
\usepackage[T1]{fontenc}
\usepackage{graphicx}
\usepackage{amsmath}
\usepackage{amsfonts}
\usepackage{url}
\usepackage{tabularx}
\usepackage{booktabs}
\usepackage{array}
\usepackage{longtable}
\usepackage{float}
\usepackage{multirow}
\usepackage{nicefrac}
\usepackage{microtype}
\usepackage{xcolor}
\usepackage{etoolbox}
\usepackage{hyperref}

\setcitestyle{authoryear,round,citesep={;},aysep={,},yysep={;}}
\hypersetup{
    colorlinks=true,
    linkcolor=blue!45!black,
    citecolor=blue!45!black,
    urlcolor=blue!60!black,
    pdftitle={VQ-LLMTS: Vector Quantization-based Large Language Models for Time Series Forecasting and Understanding},
    pdfauthor={Zha Zhongyi, Jiawen Wei, Guangrui Ma, Yanbo Chen, Yuanbo Peng}
}

\newcommand{\bestscore}[1]{\textcolor{red}{#1}}
\newcommand{\secondscore}[1]{\textcolor{blue}{\underline{#1}}}

\newcommand{\threemetrics}[3]{\shortstack{#1 / #2\\#3}}
\AtBeginEnvironment{quote}{\sloppy}

\fancypagestyle{plain}{
    \fancyhf{}
    \fancyfoot[C]{\thepage}
    
}

\title{VQ-LLMTS: Vector Quantization-based Large Language Models for Time Series Forecasting and Understanding}
\author[1,$\dagger$]{Zha Zhongyi}
\author[1,$\dagger$]{Jiawen Wei}
\author[1,$\ast$]{Guangrui Ma}
\author[1]{Yanbo Chen}
\author[1]{Yuanbo Peng}
\affil[1]{Meituan}
\affil[$\dagger$]{These authors contributed equally to this work.}
\affil[$\ast$]{Corresponding author: \texttt{maguangrui@meituan.com}}
\affil[ ]{Emails: \texttt{zhazhongyi@meituan.com}, \texttt{weijiawen@meituan.com}, \texttt{maguangrui@meituan.com}, \texttt{chenyanbo@meituan.com}, \texttt{pengyuanbo@meituan.com}}
\date{}

\begin{document}
\raggedbottom

\maketitle

\begin{abstract}
Integrating continuous time series with a discrete language-model vocabulary requires a representation that supports both numerical patterns and textual context. We propose VQ-LLMTS, which learns hierarchical temporal codes through residual vector quantization and adds them to an LLM's input and output vocabulary. A hybrid synthetic generator trains the temporal codebooks, followed by joint next-token alignment on synthetic tasks and real-world univariate series. The generative model produces text and temporal tokens through a shared head; a separately adapted regression variant provides numerical forecasts. Evaluation distinguishes history-only, history-predicted text, and target-derived oracle text. On M4, the regression variant achieves weighted OWA $0.8685$ without future text and $0.8485$ with PatchTST-predicted L2 context, although gains vary across datasets and the added TOTEM baseline remains stronger overall. The model also leads five held-out synthetic understanding metrics and achieves the lowest context-conditioned RCRPS among the compared CiK methods. Reconstruction, continuous-latent, and text-perturbation studies support the complete temporal-vocabulary framework without isolating RVQ's incremental downstream contribution.
\end{abstract}

\section{Introduction}
Time-series analysis supports decisions in energy~\citep{wolde2006electricity}, healthcare~\citep{morid2023time}, transportation~\citep{fang2022attention,li2015trend}, retail~\citep{qi2023practical}, and finance~\citep{sezer2020financial,xu2018stocknet}. Specialized foundation models learn transferable numerical patterns~\citep{ansari2024chronos,liu2024timer,das2024timesfm,woo2024moirai,rasul2023lagllama}, while LLM-based methods seek to combine temporal observations with natural-language context~\citep{liu2025survey,liu2025timeseriesanalysisbenefit}. A central design question is how to represent continuous observations within a model trained over a discrete text vocabulary~\citep{merrill2024language}.

A time series describes what has happened, whereas a promotion plan, a holiday schedule, or a store closure can describe what is expected to happen. A joint model should be able to consume these heterogeneous inputs and return either a numerical continuation or a grounded textual description. Sharing an embedding dimension alone does not provide a common generative vocabulary: a continuously projected series may be read by an LLM, while its numerical output still requires a separate interface. Conversely, textual serialization of every scalar exposes numerical precision and sequence length to the language tokenizer. These considerations motivate studying a learned temporal vocabulary; they do not imply that continuous multimodal architectures are inherently unable to generate numerical outputs.

Existing methods serialize numbers, reprogram time-series embeddings, or add continuous projections and forecasting heads. Another approach learns discrete temporal tokens, following vector quantization in image and audio modeling~\citep{razavi2019generating,ramesh2021dalle,borsos2023audiolm}. We study this approach in VQ-LLMTS, a two-stage framework that integrates hierarchical time-series codes into an LLM's input and output vocabulary.

Stage I trains a residual vector-quantized autoencoder on a hybrid synthetic generator spanning eight temporal pattern families. Its codebooks represent a signal through a sequence of coarse and residual codes. Stage II maps these codes to additional vocabulary entries, interleaves them with text, and trains the expanded language model using next-token prediction. Temporal sentinel tokens delimit numerical sequences, which can be decoded back into observations. The autoregressive variant uses a shared generation head for text and temporal tokens. VQ-LLMTS-Reg instead adapts the aligned backbone with a regression head, updating LoRA and the temporal projector alongside that head.

The framework separates \emph{representation} from \emph{prediction interface}. Learned residual codes provide the temporal vocabulary, and joint alignment makes that vocabulary usable alongside natural language. The generative model then predicts text and temporal code indices through the same causal head. The regression model reuses the aligned representation but requires task-specific adaptation; it is not obtained by replacing a head at inference without training.

Our contribution is this temporal-vocabulary integration and its evaluation for understanding and text-conditioned forecasting, not a new RVQ algorithm, next-token objective, or LoRA method. Vocabulary expansion itself is also explored by ChatTime~\citep{wang2025chattime}; our design uses learned residual codes rather than fixed scalar bins. We train alignment on synthetic task examples and real-world UTSD-1G~\citep{liu2024timer} and examine reconstruction fidelity, downstream prediction, and sensitivity to the source and accuracy of context.

Evaluation distinguishes three forecasting regimes. History-only L0 removes forecast-period text. Predicted context is extracted from PatchTST forecasts made from history alone. Oracle context is derived from observed targets and measures conditional performance with privileged information. On M4, Reg achieves weighted OWA $0.8685$ under L0 and $0.8485$ with predicted L2 text, versus $0.8683$ for Chronos and $0.6944$ for the added TOTEM baseline. Gains are dataset-dependent, and inaccurate fine-grained text can worsen forecasts. VQ-LLMTS also achieves the highest scores on five held-out synthetic understanding metrics and the lowest context-conditioned RCRPS among the compared CiK methods. These results support the complete framework while leaving the incremental downstream benefit of RVQ over same-LLM Single-VQ unresolved. Our contributions are summarized as follows:
\begin{itemize}
    \item \textbf{Learned hierarchical temporal vocabulary.} We integrate coarse and residual code indices into the LLM's vocabulary, with temporal boundary handling and a projector that connects learned code vectors to native text embeddings.
    \item \textbf{Joint language--time-series alignment.} Interleaved temporal and text tokens use a shared next-token objective, supporting both grounded description and temporal generation. A separately adapted regression variant studies the same representation with a numerical output interface.
    \item \textbf{Evaluation across context sources and representations.} Full history-only and history-predicted-context benchmarks complement oracle diagnostics, continuous-latent and Single-VQ reconstruction comparisons, fixed-weight text perturbations, and an operational retail case. We distinguish system-level evidence from component-isolating ablations.
\end{itemize}
Code is available at \url{https://anonymous.4open.science/r/VQ-LLMTS-7948/}.

\section{Related Work}
\label{literature}
\paragraph{LLM-based time-series modeling.}
Textual context can supplement numerical observations~\citep{xu2018stocknet,liu2025timeseriesanalysisbenefit}. LLMTime serializes numerical values for frozen language models~\citep{gruver2023llmtime}; Time-LLM reprograms time-series patches into text-prototype embeddings~\citep{jin2024timellm}. TEMPO combines decomposition with learnable prompts~\citep{cao2024tempo}, and TimeXL uses a multi-LLM refinement loop~\citep{jiang2025timexl}. Continuous-projection approaches include GPT4TS~\citep{zhou2023onefitsall}, AutoTimes~\citep{liu2024autotimes}, S$^2$IP-LLM~\citep{pan2024s2ipllm}, UniTime~\citep{liu2024unitime}, Meta-Transformer~\citep{zhang2023metatransformerunifiedframeworkmultimodal}, and Time-VLM~\citep{zhong2025timevlm}. Their trainable projections and output pathways vary, as do the subsets of LLM parameters they adapt. Continuous representations are not inherently incapable of contextual generation, but usually require a numerical output interface distinct from text-token prediction in these forecasting implementations~\citep{kou2025orthus}.

\paragraph{Discrete temporal representations.}
VQ maps continuous signals to learned codebook entries~\citep{gray1984vector,oord2017vqvae}. Hierarchical and residual quantization have been used in image and audio systems~\citep{razavi2019generating,ramesh2021dalle,zeghidour2022soundstream,defossez2023encodec}; discrete multimodal tokenization is surveyed by~\citet{li2026discretesurvey}. In time series, TOTEM learns VQ embeddings for general time-series analysis without integrating them into an LLM text vocabulary~\citep{talukder2024totem}. Chronos uses numerical quantization and language-model training for probabilistic forecasting~\citep{ansari2024chronos}. ChatTime expands an LLM vocabulary with discretized numerical values and supports both numerical and textual input/output~\citep{wang2025chattime}.

\paragraph{Representation, alignment, and adaptation.}
A continuous projector changes the input representation, vocabulary expansion changes the set of symbols the causal head can predict, and LoRA changes the effective backbone through low-rank updates. These are different design axes. Calling the original tensors ``frozen'' does not imply that a backbone with trainable adapters is unchanged. Likewise, a successful external VQ comparator does not replace a same-backbone quantization ablation. We explicitly report which parameters are updated and interpret the continuous/discrete and external-method comparisons at the system level.

VQ-LLMTS builds on these ideas by assigning vocabulary entries to each level of a learned residual temporal code, projecting code vectors into the LLM embedding space, and aligning interleaved text and temporal sequences under one causal objective. Its generative model supports both descriptions and forecasts; the regression variant is separately adapted for numerical prediction. Relative to TOTEM, the distinction is integration with a language-model vocabulary; relative to ChatTime, it is learned hierarchical code representation rather than fixed scalar discretization. We evaluate these complete designs without claiming that RVQ, vocabulary expansion, or autoregression is individually new, or that external comparisons isolate the benefit of any one component.

\section{VQ-LLMTS and Training Strategy}

\begin{figure}[htbp]
    \centering
    \includegraphics[width=\textwidth]{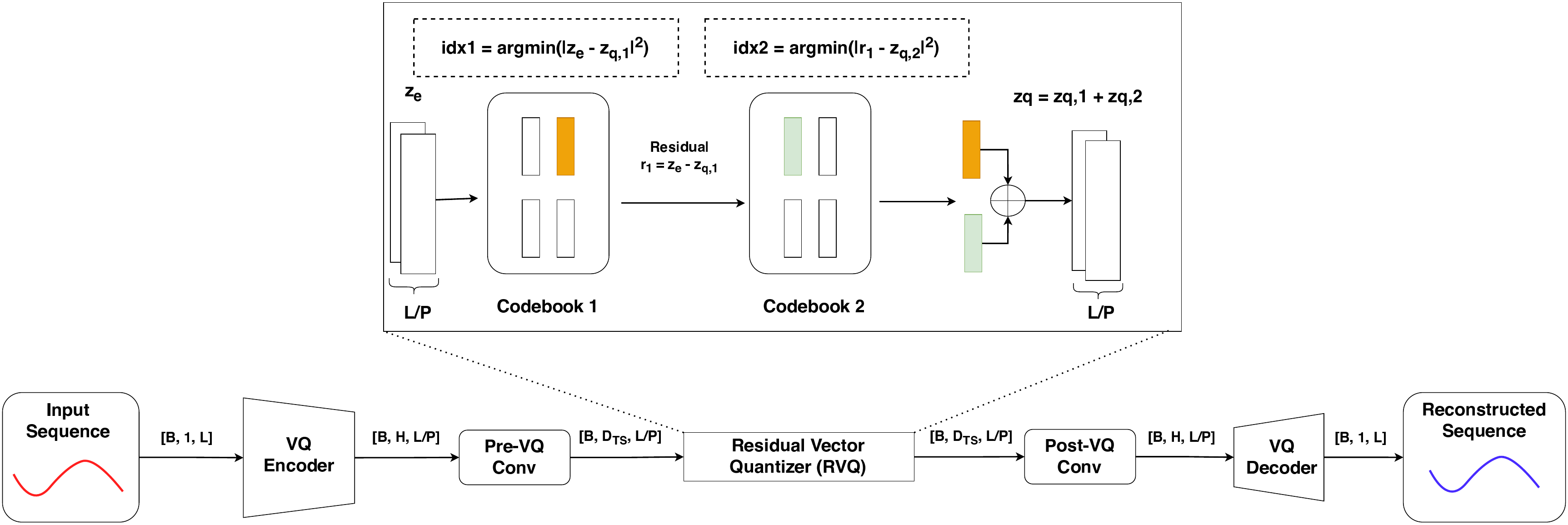} 
    \caption{Feature extraction and reconstruction with the residual vector-quantized variational autoencoder (RVQ-VAE).}
    \label{fig:vq_vae_arch}
\end{figure}

VQ-LLMTS has two stages. An RVQ autoencoder first learns discrete temporal codes (Figure~\ref{fig:vq_vae_arch}). Modality alignment then interleaves these codes with native text tokens, projects code vectors into the LLM embedding space, and trains the expanded causal model (Figure~\ref{fig:LLM_overview}).

\subsection{Residual Vector Quantized Codebook Training Strategy}

The architecture features a symmetric hierarchical encoder--decoder structure, a multi-stage residual quantizer, and a boundary-preserving padding and cropping mechanism to mitigate edge effects.

\textbf{Symmetric 1D Feature Encoder-Decoder.} 
The \textbf{Encoder} $E$ projects the input signal $x \in \mathbb{R}^{1 \times L}$ into a latent representation $z_e\in \mathbb{R}^{D_{TS} \times \frac{L}{P}}$, where $D_{TS}$ is the embedding dimension and 
$P$ denotes the effective temporal downsampling factor. To effectively capture multi-scale temporal correlations, we employ a hierarchical convolutional architecture. Each processing unit integrates a feature expansion layer to project features into a higher-dimensional manifold, a downsampling layer to reduce temporal redundancy and expand the receptive field, and a Residual Block (ResBlock1D) to ensure stable optimization and mitigate gradient degradation. In the reported configuration, the product of the layer strides gives $P=1$, so each time step corresponds to one latent patch (Appendix~\ref{app:patch_size_details}). The \textbf{Decoder} $D$ maps the quantized vector $z_q$ back to the original signal space $\hat{x} \in \mathbb{R}^{1 \times L}$. 


\textbf{Multi-stage Residual Vector Quantization (RVQ).} We use the established residual quantization procedure to decompose the latent feature vector $z_e$ into coarse and residual components. To achieve hierarchical discretization, the RVQ layer comprises $I$ codebooks $\mathcal{Q}_i=\{q_{i,1},\ldots,q_{i,K}\}\subset\mathbb{R}^{D_{TS}}$ for $i\in\{1,\ldots,I\}$, each with $K$ entries of embedding dimension $D_{TS}$. 
The first stage maps $z_e$ to the nearest code vector $z_{q,1}$ in $\mathcal{Q}_1$, capturing coarse temporal patterns. At stage $i$, the residual is $r_i=z_e-\sum_{j=1}^{i-1}z_{q,j}$ (the empty sum is zero for $i=1$), and $z_{q,i}=q_{i,k_i}$ is the nearest entry to $r_i$ in $\mathcal{Q}_i$, with $k_i\in\{1,\ldots,K\}$. The final quantized representation is $z_q=\sum_{i=1}^{I}z_{q,i}$. These operations apply independently at each latent patch. 





To ensure high-fidelity reconstruction, we use symmetric boundary \textbf{replicate padding}. This padding makes the temporal dimension compatible with the downsampling requirements of the hierarchical layers. During decoding, we enforce strict temporal alignment by \textbf{center-cropping} the output to the original length $L$ and discarding the distorted padding, as defined in equation~(\ref{decoder_x}).

\begin{equation} \label{decoder_x}
    \hat{x} = \operatorname{Crop}_{[P:P+L]}\!\left(D\!\left(z_q\!\left(E(\operatorname{Pad}_{P}(x))\right)\right)\right)
\end{equation}
The quantization process reduces the temporal resolution by a factor of $P$ and maps a length-$L$ unpadded input to $(L/P)I$ codeword indices when $P$ divides $L$ (in our configuration, $P=1$); each selected codeword is $D_{TS}$-dimensional. The resulting token count scales linearly with the input length. 


\textbf{Loss Function.} The model is optimized using a weighted sum of the reconstruction loss, $\|x-\hat{x}\|_2^2$, and the commitment loss. For each batch $B$, the total loss is defined as follows:
\begin{equation}
\mathcal{L}_{total} = \frac{1}{B}\sum_{i=1}^{B} \| x_{i} - \hat{x}_{i} \|_2^2 + \beta \cdot \frac{1}{B}\sum_{i=1}^{B} \| z_{e}(x_i) - \text{sg}[z_q(x_{i})] \|_2^2 
\end{equation}
where $z_{e}$ is the continuous encoder output, $z_q$ is the aggregated discrete vector, $\text{sg}[\cdot]$ denotes the stop-gradient operation, and $\beta$ is the commitment-loss weight. Its value and further RVQ training details are given in Appendix~\ref{RVQ_Experiments}.

\subsection{Modality Alignment Strategy}
\label{Modality_Alignment_Training}
\begin{figure}[htbp]
    \centering
    \includegraphics[width=\textwidth]{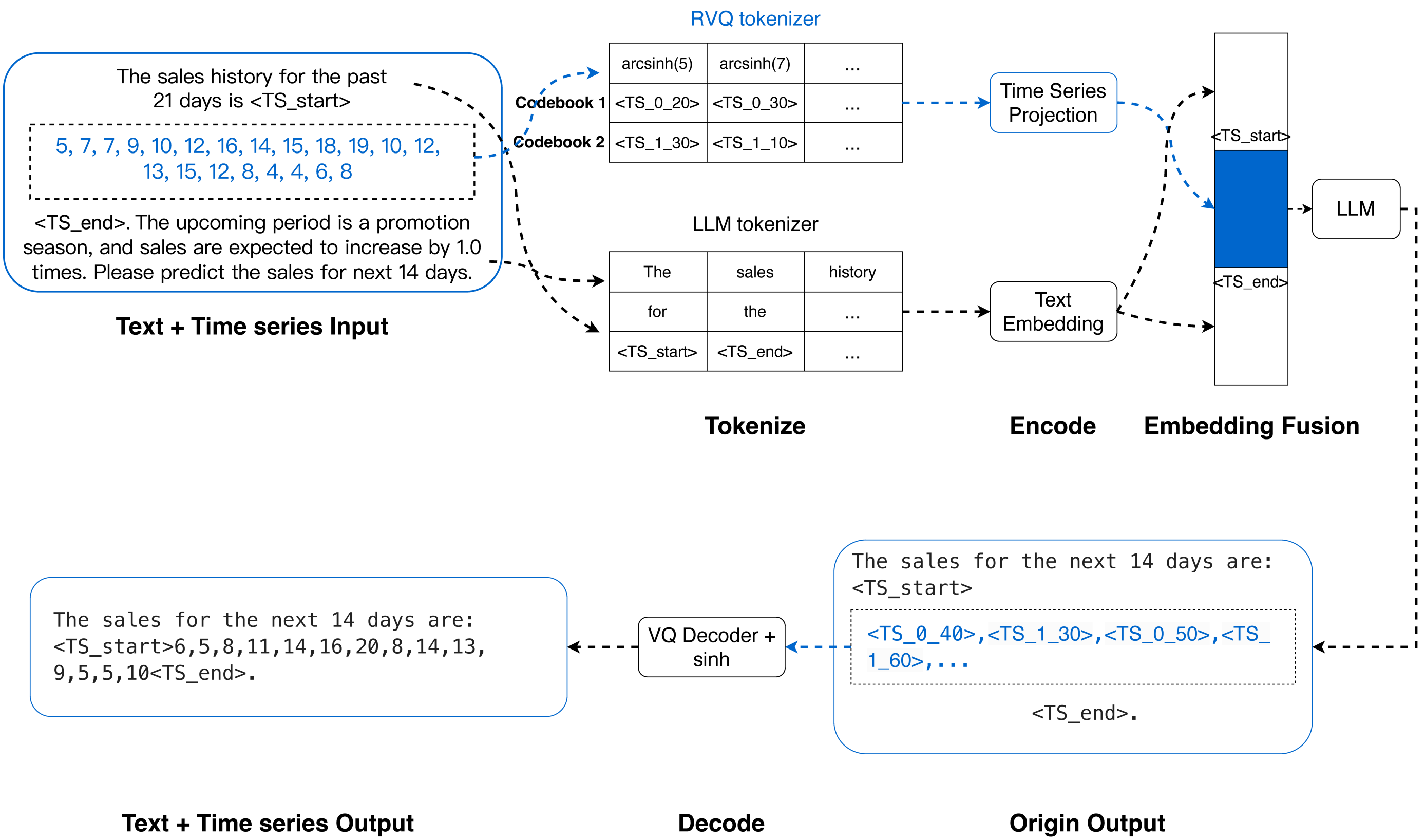} 
    \caption{Overview of the modality-alignment process. The TS-Projector aligns the embedding space of discrete temporal tokens with the LLM's text token space.}
    \label{fig:LLM_overview}
\end{figure}

We address the inherent modality discrepancy that LLMs face when dealing with time-series analysis by expanding the LLM's tokenizer to include the discrete temporal tokens derived from the VQ codebooks described above. In addition, we design a prompt template that interleaves these newly introduced temporal tokens with natural language instructions to facilitate alignment training, as illustrated in Figure~\ref{fig:LLM_overview}.


\textbf{Tokenization.} Numerical variables are converted into tokens formatted as \texttt{<TS\_i\_n>}, where $i \in \{1, \dots, I\}$ denotes the codebook level and $n \in \{1, \dots, K\}$ denotes an entry within that codebook. For each patch in chronological order, we append the indices $k_1,\ldots,k_I$ from the first through the $I$-th quantizer; the sequence then proceeds to the next patch. Although this strategy increases the total sequence length by a factor of $I$, it yields a highly efficient representation space: by employing only $I$ tokens per patch, the model is capable of characterizing up to $K^I$ unique quantized states per patch (per time step when $P=1$). This approach significantly reduces the overhead of expanding the codebook vocabulary while maintaining the expressive power required for high-fidelity signal representation. In addition, all time-series data tokens are encapsulated by special markers \texttt{<TS\_start>} and \texttt{<TS\_end>} to clearly delimit the time-series context for the LLM.


\textbf{TS-Projector Layer.} We introduce a trainable projection layer, where $W_{\text{proj}}$ denotes the TS-projection matrix in equation~(\ref{ts-projector}), to bridge the dimensional and semantic gap between the VQ codebook space and the LLM embedding space.


\textbf{Hybrid Embedding Layer.} After tokenization, for an input token index $v$, the embedding $h$ is computed by selecting the corresponding representation from either the original or the temporal vocabulary:

\begin{equation} \label{ts-projector}
h = \begin{cases} 
  E_{\text{orig}}[v] & \text{if } v \in \mathcal{V}_{\text{orig}} \\
  W_{\text{proj}} \cdot E_{\text{ts}}[v - s_{\text{ts}}] & \text{if } v \in \mathcal{V}_{\text{ts}}
\end{cases}
\end{equation}

where $\mathcal{V}_{\text{orig}}$ and $\mathcal{V}_{\text{ts}}$ denote the original LLM vocabulary and the specialized temporal vocabulary, respectively. $s_{\text{ts}}$ represents the starting index of the temporal tokens in the expanded vocabulary space. $E_{\text{orig}}$ refers to the original embedding layer of the LLM, while $E_{\text{ts}}$ stores the learned temporal token embeddings, aligned via the projection matrix $W_{\text{proj}}$.



\textbf{Output Head Expansion.} The LLM's prediction head is expanded to include the VQ codebooks, enabling the model to directly generate future temporal tokens autoregressively. Stage II transforms a pre-trained LLM (e.g., Qwen2.5-1.5B-Instruct) into a hybrid model capable of simultaneously processing raw text and compressed temporal tokens. The model receives an interleaved sequence of historical temporal data, date sequences, and descriptive textual context, autoregressively generating future trajectories. The original backbone weights remain frozen, but LoRA adapts the effective model; Stage II also updates the temporal projector and expanded language-model head. The LoRA configuration uses rank $16$, alpha $32$, and dropout $0.05$ on the attention projections and feed-forward gate/up/down projections. The objective is standard next-token prediction (NTP), not a new alignment loss. Reg adaptation instead updates LoRA, the temporal projector, and the regression head. Appendix~\ref{app:adaptation_scope} distinguishes these trainable pathways and comparator settings. During inference, the tokens generated between the \texttt{<TS\_start>} and \texttt{<TS\_end>} markers are decoded back into numerical values using the VQ decoder.




\section{Datasets, Experiments and Evaluation}
\label{Experiments}

We evaluate time-series understanding, univariate forecasting, and context-aware forecasting. Evaluation samples are disjoint from alignment training; the understanding test shares its synthetic generator and annotation scheme with training. Forecasting experiments distinguish history-only inputs, text extracted from history-based predictions, and oracle text derived from observed targets. Hardware, data splits, normalization, and adaptation settings appear in Appendix~\ref{app:forecast_training_protocols}.

\subsection{Training Data}
The Stage I hybrid generator combines eight temporal modes with amplitude variation and observation noise. We apply $\operatorname{arsinh}$ before encoding and $\sinh$ after decoding. The selected configuration uses two codebooks with $512$ entries each and latent dimension $64$; data-generation and reconstruction details appear in Appendices~\ref{VQ_Dataset} and~\ref{RVQ_Experiments}.

Stage II uses a $300{,}000$-sample synthetic alignment corpus: $100{,}000$ pattern-recognition examples, $100{,}000$ examples generated with directed dependencies, and $100{,}000$ time-series-understanding examples describing periodicity, trend, local features, and noise~\citep{xie2025chatts}. It also uses a subset of UTSD-1G~\citep{liu2024timer}, yielding $1{,}048{,}517$ non-overlapping samples with a $96$-step history and a randomly sampled $7$--$28$-step horizon. Pretraining prompts may include target-derived descriptions as supervised conditioning; these are not available in the history-only test setting. Construction details appear in Appendices~\ref{app:modality_alignment_dataset} and~\ref{app:utsd_context}.

\subsection{Time-Series Understanding}
\label{sec:ts_understanding}
The test uses independently generated values under the same generator and annotation scheme as the understanding training subset. It is a held-out-sample evaluation, not a cross-source out-of-distribution test. We report BLEU with and without numerical tokens, Regex Keyword and Regex Num attribute scores, and a $100$-point LLM-as-a-Judge score; Appendix~\ref{app:eval_ts_understanding} gives the scoring rules. VQ-LLMTS achieves the highest scores on all five metrics in Table~\ref{tab:ts_understanding}, including Regex Num $0.8821$ and LLM-Judge $77.14$. These results support numerically grounded description within the evaluated data-generation setting.
\begin{table}[h]
    \centering
    \caption{Performance Comparison for Time-Series Understanding}
    \label{tab:ts_understanding}
    \resizebox{\textwidth}{!}{%
    \begin{tabular}{lccccc}
        \toprule
        \textbf{Method} & \textbf{BLEU} & \textbf{BLEU (w/o num)} & \textbf{Regex Keyword} & \textbf{Regex Num} & \textbf{LLM-Judge (GPT-5.4)} \\
        \midrule
        Qwen2.5-1.5B & 0.3844 & 0.5433 & 0.6865 & 0.2701 & 18.45 \\
        Qwen2.5-72B & 0.4989 & 0.5645 & 0.4612 & 0.2436 & 27.77 \\
        DeepSeek-V3 & 0.6079 & 0.6941 & 0.5630 & 0.2657 & 33.26 \\
        GPT-4.1 & 0.5896 & 0.6468 & 0.6081 & 0.2753 & 34.03 \\
        GPT-5.4 & 0.6201 & 0.6701 & 0.5702 & 0.2568 & 39.99 \\
        ChatTS-14B & 0.4844 & 0.6026 & 0.5145 & 0.2711 & 52.09 \\
        \textbf{VQ-LLMTS} & \textbf{0.8879} & \textbf{0.9676} & \textbf{0.9418} & \textbf{0.8821} & \textbf{77.14} \\
        \bottomrule
    \end{tabular}%
    }
\end{table}

\subsection{Univariate Forecasting}
\label{sec:univariate_benchmark}
\paragraph{Datasets and input regimes.}
Experiment A uses eight public datasets with chronological training, validation, and test partitions, a $96$-step history, and a $28$-step horizon. Experiment B uses the six M4 frequency groups and their official horizons, totaling $100{,}000$ test series. We report standardized-space MAE/MSE for A and sMAPE/MASE/OWA for B. Dataset statistics and metric definitions appear in Appendix~\ref{app:full_benchmark_results} and Appendix~\ref{app:forecast_metrics}.

L0 retains the numerical history and history-derived descriptions but removes all forecast-period text. In the predicted-context setting, PatchTST first forecasts from history alone; the same rules then extract L1--L4 descriptions from its predictions, without consulting test targets. Oracle L1--L4 instead use observed target windows. L1 describes direction; L2 adds shape and coarse extrema locations; L3 adds coarse level transitions; L4 adds six-segment relative levels and exact extrema positions. Oracle text contains privileged future information even though it omits target values. We report it separately as a conditional diagnostic, not a deployable history-only forecast or a guaranteed upper bound.

\paragraph{Models and adaptation.}
We compare the same Qwen2.5-1.5B-Instruct backbone without temporal vocabulary expansion, the autoregressive VQ-LLMTS variant, and VQ-LLMTS-Reg. Reg initializes from the aligned model and jointly adapts LoRA, the temporal projector, and a horizon-specific regression head. The no-VQ control and Continuous VAE + Qwen2.5 comparator also use LoRA; none is a fully frozen LLM. External baselines include pretrained time-series models, LLM-based methods, task-specific predictors, TOTEM~\citep{talukder2024totem}, and ChatTime~\citep{wang2025chattime}. They follow their respective adaptation protocols. Consequently, external comparisons evaluate complete systems rather than isolate quantization or adaptation effects. Original Time-LLM and ChatTime results use oracle L2 text, whereas the other external baselines receive no target-derived text. Complete benchmark results appear in Tables~\ref{tab:univariate_forecast} and~\ref{tab:m4_benchmark}; supplementary diagnostics and comparator details appear in Appendix~\ref{app:supplementary_forecasting}.

\paragraph{Experiment A: short-horizon results.}
Table~\ref{tab:univariate_forecast} retains all original baselines and adds TOTEM, ChatTime, and VQ-LLMTS-Reg under L0 and predicted L2. The corresponding no-VQ and autoregressive L0 comparisons remain in Appendix~\ref{app:predicted_context}. Red and blue-underlined scores mark the best and second-best distinct results separately within the leakage-free and oracle panels. Under L0, Reg improves MAE and MSE over the no-VQ control on seven of eight datasets, but not ILI. It has lower MAE than TOTEM on seven datasets and lower MAE than oracle-L2 ChatTime on all eight, although the latter comparison is not input-matched. Against the original 15 baselines, L0 Reg has the lowest ETTh2 MSE and second-lowest Weather and Traffic MAE. It is not uniformly best, particularly on ILI. Predicted L2 improves both MAE and MSE over L0 only on ETTh1 and ILI. The oracle-L2 results are generally stronger, but do not establish history-only superiority.
\paragraph{Experiment B: M4 results.}
Table~\ref{tab:m4_benchmark} retains the complete sMAPE/MASE/OWA comparison for all original baselines, adds the supplementary configurations, and uses the same panel-specific red/blue rankings. L0 Reg achieves series-count-weighted OWA $0.8685$, versus $1.0840$ for the no-VQ control, $0.9794$ for PatchTST, $0.8937$ for S$^2$IP-LLM, and $0.8683$ for Chronos. Predicted L2 reduces OWA to $0.8485$, improving on L0 in five of six frequency groups, but worsening Yearly. This is lower than all 15 original baseline values; the added history-only TOTEM comparator remains better overall at $0.6944$. Thus, the pipeline is a selective enhancement rather than a universal gain or a best-overall result across the expanded comparison pool. The two prediction variants also behave differently: L0 VQ-LLMTS is better on Hourly ($0.6515$ versus $0.8769$), whereas Reg is better on Quarterly and Monthly.
\subsection{Representation and Context Diagnostics}
\label{sec:representation_context}
\paragraph{Reconstruction and downstream evidence.}
On $100{,}000$ synthetic training sequences and $10{,}000$ test sequences of length $100$, two-layer RVQ reduces reconstruction MAE from $0.5796$ for independently trained Single-VQ to $0.1344$, a $76.8\%$ reduction. It uses $18$ rather than $9$ bits per step and doubles the codebook buffer; inference throughput decreases from $226{,}861$ to $153{,}584$ sequences/s. Continuous VAE reconstructs more accurately at MAE $0.04589$, but Reg has lower forecasting MAE on all eight standard datasets and lower OWA on five of six M4 groups under the same L2 text. The first-codebook-only reconstruction of the already trained RVQ has MAE $0.6632$, distinct from independently training Single-VQ. This confirms that the trained decoder uses the residual stage, but does not measure its downstream contribution after LLM alignment. The VQ-LLMTS continuous-latent comparison also favors temporal tokens on $9/14$ datasets using MAE/OWA. Thus, better reconstruction is not by itself sufficient for better forecasting. This supports the complete discrete-token framework, not a causal claim that reconstruction or RVQ alone explains forecasting gains. The continuous comparator has a different latent-output pathway, and a matched same-LLM Single-VQ/RVQ forecasting ablation is not available. Full reconstruction, cost, and downstream results appear in Tables~\ref{tab:rebuttal_r1_reconstruction} and~\ref{tab:rebuttal_r2_continuous_vae}.

\paragraph{Text detail and perturbation.}
With PatchTST-derived text, weighted M4 OWA at L0--L4 is $0.8685$, $0.9291$, $0.8485$, $0.8712$, and $1.0151$. L2 is best in this comparison; more detail does not guarantee better forecasts. In the oracle diagnostic, L4 reduces Reg error relative to L2 on $12/14$ datasets. Holding weights, histories, and numerical targets fixed, L4 trend reversal increases Reg error on $13/14$ datasets, and combined trend, extrema, and segment perturbations increase error on all $14$, with particularly pronounced degradation at the L4 level in several datasets. For ETTh1, Reg MAE rises from $0.090262$ to $0.1634$ after trend reversal. Hourly Reg is nearly invariant to these perturbations despite poor oracle-L4 OWA, while VQ-LLMTS is more responsive. This distinction cautions against interpreting every detail-related gain as effective context use. The median oracle-L4/L2 error ratios are $0.8770$ for Reg and $0.7853$ for VQ-LLMTS. These aggregate improvements coexist with important failures: oracle-L4 Reg OWA is $2.5761$ on Hourly, compared with $1.2106$ at L2, and ILI MAE rises from $1.9110$ to $2.1045$. For history-predicted Hourly text, L1 and L4 yield OWA $11.5306$ and $27.8049$, respectively. Detailed descriptions of an inaccurate first-stage forecast can therefore magnify rather than repair its errors. Appendix~\ref{app:text_perturbation} reports the complete L1--L4 matrix for both heads and the Hourly/ILI diagnostics.

\subsection{Context-Aware Forecasting}
\label{sec:cik}
CiK provides external textual context on its official test set of $355$ instances from $71$ tasks. We report capped, task-normalized Reweighted CRPS (RCRPS), overall CRPS, RoI and Non-RoI CRPS, and Constraint CRPS; Appendix~\ref{app:cik_metrics} defines these metrics. VQ-LLMTS has the lowest context-conditioned RCRPS among the compared methods ($0.2730$) and Constraint CRPS $0.0259$ in Table~\ref{tab:cik_benchmark}. Its RCRPS decreases from $0.2820$ without context, but the paired task-cluster bootstrap $95\%$ interval for the improvement is $[-0.010408,0.025045]$ and includes zero. The point estimates therefore do not establish a statistically significant context gain.
\begin{table*}[!t]
    \centering
    \caption{Experiment A: short-horizon forecasting results. MAE / MSE in standardized space (lower is better). Red and blue-underlined values indicate the best and second-best distinct scores per dataset and metric within each input regime; ties at the reported precision receive the same marking. Predicted L2 uses history-only PatchTST forecasts; oracle L2 uses observed targets.}
    \label{tab:univariate_forecast}
    \label{tab:univariate_forecast_full}
    \scriptsize
    \setlength{\tabcolsep}{2pt}
    \renewcommand{\arraystretch}{0.94}
    \resizebox{\textwidth}{!}{%
    \begin{tabular}{lcccccccc}
        \toprule
        \textbf{Method} & \textbf{ETTh1} & \textbf{ETTh2} & \textbf{ETTm1} & \textbf{ETTm2} & \textbf{Electricity} & \textbf{ILI} & \textbf{Traffic} & \textbf{Weather} \\
        \textbf{Metric} & MAE / MSE & MAE / MSE & MAE / MSE & MAE / MSE & MAE / MSE & MAE / MSE & MAE / MSE & MAE / MSE \\
        \midrule
        \multicolumn{9}{l}{\textbf{Language-model backbones}} \\
        GPT4TS & \bestscore{0.1158} / \bestscore{0.0235} & \bestscore{0.1814} / 0.0646 & \secondscore{0.0676} / 0.0102 & \secondscore{0.0784} / \secondscore{0.0153} & 0.2062 / 0.0811 & \bestscore{1.1460} / \secondscore{3.4438} & 0.2199 / 0.1330 & 0.0182 / 0.0007 \\
        S$^2$IP-LLM & \secondscore{0.1165} / \secondscore{0.0237} & 0.1905 / 0.0667 & \bestscore{0.0675} / \bestscore{0.0091} & \bestscore{0.0757} / \bestscore{0.0149} & \secondscore{0.2055} / \secondscore{0.0786} & 1.3009 / 3.8330 & 0.2204 / 0.1386 & 0.0185 / 0.0007 \\
        \midrule
        \multicolumn{9}{l}{\textbf{Pretrained time-series models}} \\
        Chronos & 0.1464 / 0.0375 & 0.1994 / 0.0782 & 0.0921 / 0.0168 & 0.0885 / 0.0223 & 0.2197 / 0.0977 & 1.4715 / 5.2068 & \bestscore{0.1328} / \bestscore{0.1008} & \bestscore{0.0127} / \bestscore{0.0004} \\
        Timer & 0.1692 / 0.0465 & 0.3234 / 0.1711 & 0.1204 / 0.0247 & 0.2823 / 0.1305 & 1.0026 / 1.2426 & 2.2685 / 8.5178 & 0.8237 / 0.9830 & 0.0235 / 0.0010 \\
        TOTEM & 0.1364 / 0.0317 & 0.2095 / 0.0756 & 0.0819 / 0.0127 & 0.1260 / 0.0311 & 0.2143 / 0.0854 & 1.6937 / 6.7031 & 0.2281 / 0.1490 & 0.0187 / 0.0008 \\
        \midrule
        \multicolumn{9}{l}{\textbf{Forecasting-specific models}} \\
        DLinear & 0.1209 / 0.0254 & 0.1867 / 0.0646 & 0.0799 / 0.0127 & 0.0886 / 0.0191 & 0.2114 / 0.0864 & 1.5081 / 4.5915 & 0.3166 / 0.2300 & 0.0255 / 0.0013 \\
        PatchTST & 0.1187 / 0.0247 & \secondscore{0.1855} / 0.0643 & 0.0680 / \secondscore{0.0092} & 0.0828 / 0.0167 & 0.2373 / 0.0950 & \secondscore{1.1683} / \bestscore{3.3853} & 0.2119 / 0.1310 & 0.0165 / 0.0006 \\
        TimesNet & 0.1216 / 0.0257 & 0.1876 / \secondscore{0.0638} & 0.0693 / 0.0095 & 0.0823 / 0.0181 & \bestscore{0.2013} / \bestscore{0.0762} & 1.1708 / 3.6122 & 0.1683 / 0.1158 & 0.0188 / 0.0007 \\
        FEDformer & 0.1323 / 0.0287 & 0.2036 / 0.0707 & 0.0733 / 0.0102 & 0.0988 / 0.0200 & 0.2352 / 0.1007 & 1.3730 / 4.5006 & 0.2749 / 0.1864 & 0.0341 / 0.0020 \\
        Autoformer & 0.1764 / 0.0504 & 0.2703 / 0.1206 & 0.2309 / 0.0919 & 0.2931 / 0.1353 & 0.2313 / 0.0979 & 1.9311 / 7.3023 & 0.2139 / 0.1452 & 0.4149 / 0.2341 \\
        Nonstat. & 0.1300 / 0.0296 & 0.1907 / 0.0659 & 0.0726 / 0.0102 & 0.0886 / 0.0176 & 0.2641 / 0.1261 & 1.4807 / 5.4365 & 0.2319 / 0.1635 & 0.0220 / 0.0009 \\
        ETSformer & 0.1497 / 0.0365 & 0.2440 / 0.0966 & 0.1393 / 0.0335 & 0.2788 / 0.1346 & 0.2808 / 0.1400 & 1.5645 / 5.3189 & 0.4467 / 0.3718 & 0.0757 / 0.0094 \\
        LightTS & 0.1307 / 0.0311 & 0.1900 / 0.0662 & 0.0744 / 0.0107 & 0.0928 / 0.0205 & 0.2124 / 0.0880 & 1.5199 / 4.6148 & 0.2862 / 0.2007 & 0.0252 / 0.0013 \\
        Informer & 0.2312 / 0.0834 & 0.2750 / 0.1241 & 0.1058 / 0.0189 & 0.1201 / 0.0273 & 0.2564 / 0.1131 & 1.7666 / 8.0390 & 0.2406 / 0.1675 & 0.0335 / 0.0019 \\
        Reformer & 0.2387 / 0.0916 & 0.2822 / 0.1298 & 0.1516 / 0.0408 & 0.2112 / 0.0812 & 0.3412 / 0.1985 & 1.7121 / 7.9650 & 0.3541 / 0.3019 & 0.0388 / 0.0028 \\
        \midrule
        \multicolumn{9}{l}{\textbf{Without future text}} \\
        VQ-LLMTS-Reg (L0) & 0.1354 / 0.0324 & 0.1873 / \bestscore{0.0631} & 0.0755 / 0.0113 & 0.1014 / 0.0230 & 0.2094 / 0.0792 & 2.0127 / 7.3987 & 0.1665 / \secondscore{0.1074} & \secondscore{0.0136} / \secondscore{0.0005} \\
        VQ-LLMTS-Reg (pred. L2) & 0.1330 / 0.0314 & 0.1954 / 0.0702 & 0.0768 / 0.0116 & 0.1014 / 0.0231 & 0.2120 / 0.0818 & 1.9587 / 7.3173 & 0.1694 / 0.1094 & 0.0137 / \secondscore{0.0005} \\
        \midrule
        \multicolumn{9}{l}{\textbf{Oracle: target-derived L2 (privileged future information)}} \\
        Time-LLM & 0.1228 / 0.0258 & 0.2009 / 0.0717 & \secondscore{0.0713} / \secondscore{0.0099} & 0.0987 / \secondscore{0.0209} & 0.2341 / \secondscore{0.0982} & 2.2189 / 8.5250 & 0.2724 / 0.1730 & 0.0159 / 0.0005 \\
        ChatTime & 0.1385 / 0.0339 & 0.2601 / 0.1250 & 0.0847 / 0.0144 & 0.2037 / 0.1033 & 0.3111 / 0.2186 & 2.1493 / 10.9957 & 0.3704 / 0.4269 & 0.0145 / 0.0006 \\
        LLM-SFT & 0.1593 / 0.0452 & 0.2925 / 0.1622 & 0.1134 / 0.0259 & 0.3141 / 0.2204 & 0.3204 / 0.2931 & \secondscore{1.6674} / \secondscore{5.9906} & 0.3222 / 0.4347 & 0.0189 / 0.0009 \\
        VQ-LLMTS & \secondscore{0.1180} / \secondscore{0.0243} & \secondscore{0.1805} / \secondscore{0.0629} & 0.0941 / 0.0126 & \secondscore{0.0986} / 0.0219 & \secondscore{0.2298} / 0.1059 & \bestscore{1.2653} / \bestscore{4.3891} & \bestscore{0.1342} / \secondscore{0.1194} & \secondscore{0.0133} / \secondscore{0.0004} \\
        VQ-LLMTS-Reg & \bestscore{0.1087} / \bestscore{0.0201} & \bestscore{0.1608} / \bestscore{0.0460} & \bestscore{0.0616} / \bestscore{0.0071} & \bestscore{0.0848} / \bestscore{0.0149} & \bestscore{0.2046} / \bestscore{0.0764} & 1.9110 / 6.7587 & \secondscore{0.1663} / \bestscore{0.1031} & \bestscore{0.0103} / \bestscore{0.0003} \\
        \bottomrule
    \end{tabular}%
    }
\end{table*}

\begin{table*}[!t]
    \centering
    \caption{Experiment B: M4 forecasting results. sMAPE / MASE / OWA (lower is better). Red and blue-underlined values indicate the best and second-best distinct scores per frequency and metric within each input regime. Predicted L2 uses history-only PatchTST forecasts; oracle L2 is target-derived. Weighted averages use official series counts.}
    \label{tab:m4_benchmark}
    \label{tab:m4_benchmark_full}
    \label{tab:rebuttal_zero_leakage_m4}
    \scriptsize
    \setlength{\tabcolsep}{1.5pt}
    \renewcommand{\arraystretch}{0.93}
    \resizebox{\textwidth}{!}{%
    \begin{tabular}{lccccccc}
        \toprule
        \textbf{Method} & \textbf{Yearly} & \textbf{Quarterly} & \textbf{Monthly} & \textbf{Weekly} & \textbf{Daily} & \textbf{Hourly} & \textbf{Weighted avg.} \\
        \textbf{Metric} & sMAPE / MASE / OWA & sMAPE / MASE / OWA & sMAPE / MASE / OWA & sMAPE / MASE / OWA & sMAPE / MASE / OWA & sMAPE / MASE / OWA & sMAPE / MASE / OWA \\
        \midrule
        \multicolumn{8}{l}{\textbf{Language-model backbones}} \\
        GPT4TS & 17.0661 / 3.6988 / 0.9875 & 12.7041 / 1.4309 / 1.0985 & 15.6439 / 1.0923 / 1.0558 & 13.9463 / 5.2707 / 1.7101 & 3.5336 / 3.6923 / 1.1433 & 39.3390 / 10.6838 / 3.3004 & 14.8456 / 1.9377 / 1.0657 \\
        S$^2$IP-LLM & \bestscore{13.7540} / \secondscore{3.1489} / \bestscore{0.8170} & 10.3669 / 1.1892 / 0.9043 & 13.0271 / 0.9603 / 0.9030 & 13.9334 / 5.3063 / 1.7158 & 3.1951 / 3.4621 / 1.0526 & 18.4118 / 2.9382 / 1.1142 & 12.1658 / 1.6481 / 0.8937 \\
        \midrule
        \multicolumn{8}{l}{\textbf{Pretrained time-series models}} \\
        Chronos & 13.9326 / 3.2183 / \secondscore{0.8312} & 10.0992 / 1.1657 / 0.8836 & 12.4893 / 0.9209 / 0.8659 & 11.3930 / 2.7463 / 1.1162 & \secondscore{3.1173} / \secondscore{3.3832} / \secondscore{1.0278} & \bestscore{11.0492} / \bestscore{0.9371} / \bestscore{0.4962} & 11.8416 / \secondscore{1.6187} / 0.8683 \\
        Timer & 29.7096 / 8.6761 / 2.0005 & 23.5891 / 3.0528 / 2.1842 & 28.1291 / 2.4388 / 2.1216 & 15.5956 / 10.0803 / 2.6659 & 6.0070 / 6.4373 / 1.9680 & 19.5097 / 3.2636 / 1.2120 & 26.3872 / 4.2206 / 2.1005 \\
        TOTEM & \secondscore{13.8814} / 3.3300 / 0.8430 & \bestscore{7.8981} / \bestscore{0.9216} / \bestscore{0.6947} & \bestscore{8.9814} / \bestscore{0.6440} / \bestscore{0.6142} & \bestscore{6.8395} / \secondscore{1.7502} / \bestscore{0.6879} & \bestscore{2.4692} / \bestscore{2.6177} / \bestscore{0.8047} & 15.3606 / \secondscore{1.2315} / \secondscore{0.5943} & \bestscore{9.5919} / \bestscore{1.4182} / \bestscore{0.6944} \\
        \midrule
        \multicolumn{8}{l}{\textbf{Forecasting-specific models}} \\
        DLinear & 15.0528 / 3.2576 / 0.8704 & 11.1498 / 1.2876 / 0.9757 & 14.0447 / 0.9941 / 0.9542 & 11.9434 / 4.5392 / 1.4690 & 3.4003 / 3.6616 / 1.1167 & 19.5565 / 3.0386 / 1.1663 & 13.1471 / 1.7191 / 0.9497 \\
        PatchTST & 14.7985 / \bestscore{3.1354} / 0.8472 & 11.3312 / 1.2933 / 0.9861 & 14.6465 / 1.0210 / 0.9877 & 13.5075 / 4.2157 / 1.4962 & 3.9901 / 4.3148 / 1.3132 & 36.0987 / 10.2017 / 3.1116 & 13.5201 / 1.7614 / 0.9794 \\
        TimesNet & 15.6463 / 3.3827 / 0.9043 & 11.8011 / 1.3148 / 1.0152 & 14.9097 / 1.0756 / 1.0225 & 14.8580 / 3.5761 / 1.4547 & 3.7222 / 3.9243 / 1.2097 & 32.7514 / 8.3201 / 2.6277 & 13.9338 / 1.8230 / 1.0097 \\
        FEDformer & 15.2822 / 3.2198 / 0.8726 & 12.4508 / 1.3753 / 1.0668 & 16.0398 / 1.1115 / 1.0785 & 14.6180 / 5.2281 / 1.7390 & 4.8830 / 5.2656 / 1.6048 & 34.7839 / 11.4029 / 3.3266 & 14.6051 / 1.8927 / 1.0623 \\
        Autoformer & 15.4419 / 3.2932 / 0.8868 & 12.4874 / 1.4718 / 1.1036 & 19.8692 / 1.5759 / 1.4296 & 14.5206 / 5.2868 / 1.7443 & 5.2356 / 5.7592 / 1.7380 & 31.8944 / 8.4705 / 2.6359 & 16.4913 / 2.1646 / 1.2457 \\
        Nonstat. & 15.6765 / 3.3604 / 0.9024 & 12.2540 / 1.4210 / 1.0745 & 15.2982 / 1.1768 / 1.0835 & 16.3275 / 5.4793 / 1.8776 & 3.5819 / 3.7509 / 1.1602 & 44.3851 / 12.5744 / 3.8323 & 14.2835 / 1.9091 / 1.0572 \\
        ETSformer & 19.1313 / 4.2796 / 1.1237 & 11.4992 / 1.3452 / 1.0126 & 15.0370 / 1.1164 / 1.0461 & 11.5263 / 3.0216 / 1.1731 & 3.6734 / 3.9173 / 1.2006 & 23.8485 / 4.1071 / 1.5061 & 14.6731 / 2.0365 / 1.0648 \\
        LightTS & 15.0725 / 3.2680 / 0.8723 & 11.4831 / 1.2707 / 0.9847 & 15.1231 / 1.0577 / 1.0215 & 13.4825 / 4.5199 / 1.5496 & 3.4557 / 3.6452 / 1.1233 & 24.7434 / 3.7873 / 1.4637 & 13.7786 / 1.7503 / 0.9864 \\
        Informer & 15.4954 / 3.2573 / 0.8839 & 12.1014 / 1.3605 / 1.0455 & 16.4672 / 1.2385 / 1.1531 & 12.6385 / 4.8070 / 1.5552 & 3.8056 / 4.0035 / 1.2354 & 46.4352 / 16.8923 / 4.7895 & 14.7710 / 1.9266 / 1.0853 \\
        Reformer & 16.9699 / 3.5955 / 0.9715 & 13.1499 / 1.4995 / 1.1438 & 16.4852 / 1.2646 / 1.1660 & 16.1326 / 5.8498 / 1.9336 & 3.9842 / 4.2292 / 1.2992 & 39.9732 / 11.4359 / 3.4747 & 15.3638 / 2.0409 / 1.1339 \\
        \midrule
        \multicolumn{8}{l}{\textbf{Without future text}} \\
        VQ-LLMTS-Reg (L0) & 15.0238 / 3.3347 / 0.8791 & 9.9979 / 1.1220 / 0.8631 & 12.1906 / 0.8857 / 0.8392 & 7.4203 / 1.8115 / 0.7301 & 3.5834 / 3.9107 / 1.1850 & \secondscore{14.9595} / 2.4081 / 0.8769 & 11.9465 / 1.6432 / 0.8685 \\
        VQ-LLMTS-Reg (pred. L2) & 16.3891 / 3.6745 / 0.9636 & \secondscore{9.8748} / \secondscore{1.0942} / \secondscore{0.8474} & \secondscore{11.2674} / \secondscore{0.8056} / \secondscore{0.7694} & \secondscore{7.1949} / \bestscore{1.7264} / \secondscore{0.7023} & 3.4735 / 3.7280 / 1.1390 & 15.4832 / 2.2148 / 0.8391 & \secondscore{11.7846} / 1.6674 / \secondscore{0.8485} \\
        \midrule
        \multicolumn{8}{l}{\textbf{Oracle: target-derived L2 (privileged future information)}} \\
        Time-LLM & 16.3526 / 3.3166 / 0.9176 & 13.0001 / 1.4962 / 1.1358 & 16.3899 / 1.2029 / 1.1337 & 17.3859 / 5.8352 / 1.9994 & 3.5874 / 3.8253 / 1.1724 & 26.4011 / 5.4604 / 1.8580 & 15.0716 / 1.9046 / 1.0922 \\
        ChatTime & 19.0484 / 4.6653 / 1.1686 & \secondscore{9.5775} / 1.2233 / \secondscore{0.8811} & \bestscore{10.4111} / \secondscore{0.8069} / \secondscore{0.7410} & \secondscore{8.0307} / \secondscore{2.0194} / \secondscore{0.8011} & \secondscore{2.6386} / \secondscore{2.8574} / \secondscore{0.8692} & \secondscore{14.2013} / \secondscore{1.4722} / \secondscore{0.6317} & \secondscore{11.8762} / 1.8880 / \secondscore{0.8782} \\
        LLM-SFT & \secondscore{12.8409} / 7.2972 / 1.3109 & 10.4044 / 2.0915 / 1.2351 & 14.3071 / 3.4914 / 2.1373 & 10.0252 / 3.3594 / 1.1518 & 3.2588 / 3.2918 / 1.0371 & 27.1956 / 2.8414 / 1.3329 & 12.6042 / 4.0191 / 1.6773 \\
        VQ-LLMTS & 13.1923 / \bestscore{2.7331} / \secondscore{0.7475} & 11.2276 / \secondscore{1.1381} / 0.9247 & 16.9670 / 1.2380 / 1.1703 & 9.2290 / 2.3424 / 0.9254 & 3.7289 / 4.1916 / 1.2515 & \bestscore{14.1839} / \bestscore{1.0451} / \bestscore{0.6040} & 14.1225 / \secondscore{1.6859} / 1.0143 \\
        VQ-LLMTS-Reg & \bestscore{12.5648} / \secondscore{2.7861} / \bestscore{0.7349} & \bestscore{8.9807} / \bestscore{0.9701} / \bestscore{0.7615} & \secondscore{10.9303} / \bestscore{0.7676} / \bestscore{0.7397} & \bestscore{6.6688} / \bestscore{1.7700} / \bestscore{0.6826} & \bestscore{2.3370} / \bestscore{2.3965} / \bestscore{0.7492} & 16.6110 / 3.6346 / 1.2106 & \bestscore{10.4833} / \bestscore{1.3648} / \bestscore{0.7460} \\
        \bottomrule
    \end{tabular}%
    }
\end{table*}

\begin{table}[!t]
\centering
\caption{CiK forecasting with VQ-LLMTS (lower is better). RCRPS is the primary score; red and blue-underlined entries mark the best and second-best distinct results per metric across all rows.}
    \label{tab:cik_benchmark}
    \small
    \setlength{\tabcolsep}{3.8pt}
    \begin{tabular}{l c c c c c c}
        \toprule
        \textbf{Model} & \textbf{Ctx.} & \textbf{RCRPS}$\downarrow$ & \textbf{CRPS}$\downarrow$ & \textbf{RoI CRPS}$\downarrow$ & \textbf{Non-RoI CRPS}$\downarrow$ & \textbf{Constraint CRPS}$\downarrow$ \\
        \midrule
        \multirow{2}{*}{VQ-LLMTS} & Yes & \textcolor{red}{0.2730} & \textcolor{red}{0.2471} & \textcolor{red}{0.2751} & \textcolor{blue}{\underline{0.2191}} & \textcolor{blue}{\underline{0.0259}} \\
         & No & \textcolor{blue}{\underline{0.2820}} & \textcolor{blue}{\underline{0.2598}} & \textcolor{blue}{\underline{0.2912}} & 0.2284 & \textcolor{red}{0.0222} \\
        \midrule
        \multirow{2}{*}{DeepSeek-V4} & Yes & 0.3538 & 0.3087 & 0.3374 & 0.2800 & 0.0451 \\
         & No & 0.3540 & 0.3088 & 0.3375 & 0.2801 & 0.0451 \\
        \midrule
        \multirow{2}{*}{Qwen2.5-1.5B-Instruct} & Yes & 0.5508 & 0.4426 & 0.4790 & 0.4062 & 0.1158 \\
         & No & 0.5991 & 0.3521 & 0.3809 & 0.3233 & 0.2470 \\
        \midrule
        Chronos & n/a & 0.3906 & 0.2651 & 0.3195 & \textcolor{red}{0.2107} & 0.1255 \\
        \midrule
        \multirow{2}{*}{UniTime} & Yes & 0.3645 & 0.2645 & 0.2953 & 0.2337 & 0.1000 \\
         & No & 0.3992 & 0.2685 & 0.2992 & 0.2378 & 0.1307 \\
        \midrule
        \multirow{2}{*}{Time-LLM} & Yes & 0.6577 & 0.3035 & 0.3326 & 0.2744 & 0.3542 \\
         & No & 0.5839 & 0.3039 & 0.3327 & 0.2752 & 0.2800 \\
        \bottomrule
    \end{tabular}
\end{table}

\paragraph{Operational retail context.}
An anonymized retail evaluation uses a $35$-day sales history and operational text describing anticipated peaks and store events. Unlike oracle benchmark prompts, this information is intended to be known before sales occur, for example through holiday planning and store-event schedules. Over a $24$-day 2026 Spring/Lantern Festival test, VQ-LLMTS improves $1-\mathrm{WMAPE}$ from $71.05\%$ to $77.52\%$ relative to a production Transformer with holiday covariates. Table~\ref{tab:rebuttal_r6_retail} reports the overall and festival-specific gains. This is system-level evidence from one deployment setting, not an input- or adaptation-matched component ablation; the available record does not establish a timestamped prompt-provenance audit or confidence interval. Appendix~\ref{app:retail_case} specifies the evidence boundaries.
\begin{table}[!t]
\centering
\caption{Operational retail forecasting ($1-\mathrm{WMAPE}$, higher is better). Gains are percentage points.}
\label{tab:rebuttal_r6_retail}
\small
\setlength{\tabcolsep}{6pt}
\begin{tabular}{@{}lccc@{}}
\toprule
Model & Overall (24 days) & Spring Festival & Lantern Festival \\
\midrule
Production Transformer & 71.05\% & 62.20\% & 59.58\% \\
VQ-LLMTS & 77.52\% & 74.52\% & 66.33\% \\
Gain & +6.47 pp & +12.32 pp & +6.75 pp \\
\bottomrule
\end{tabular}
\end{table}

\section{Conclusion}
\label{conclusion}
VQ-LLMTS integrates learned hierarchical temporal codes into an LLM's input and output vocabulary and aligns text and time series through next-token prediction. The same generative backbone supports time-series descriptions and conditional forecasting, while a separately adapted regression variant provides numerical forecasts. The evaluated framework performs well on held-out synthetic understanding examples and CiK. History-only and predicted-context results establish forecasting capability without test-target text, with competitive but dataset-dependent performance. Reconstruction and continuous-latent comparisons support the representation design without isolating the downstream benefit of each component.

\paragraph{Limitations.}
With unit-stride encoding and two codebooks, temporal token count grows as twice the sequence length, increasing context-window and autoregressive inference costs. The oracle experiments use target-derived information and should not be read as practical history-only performance; predicted text can also hurt accuracy, especially when fine-grained cues are unreliable. We have not established the incremental forecasting benefit of RVQ over an independently aligned Single-VQ tokenizer within the same LLM, nor separately isolated LoRA, projector, and prediction-head effects. External baselines have different adaptation budgets. Understanding evaluation shares the training generator, the CiK context-gain confidence interval includes zero, and the retail evidence comes from one setting without a matched component ablation. Broader real-world understanding tests, matched downstream ablations, and more token-efficient representations remain open directions.
\label{sec:limitations_end}
\typeout{VQLLMTS-LIMITATIONS-END-PAGE: \thepage}

\bibliography{ref}
\bibliographystyle{plainnat}

\appendix
\section{Technical Appendices and Supplementary Material}

\subsection{Supplementary Forecasting Evidence and Adaptation Scope}
\label{app:supplementary_forecasting}
\begingroup
\raggedbottom
\setlength{\intextsep}{8pt}

\newcommand{\tableReconstructionComparison}{%
\begin{table}[H]
    \centering
    \caption{Reconstruction fidelity and cost. Only MAE and MSE are ranked ($\downarrow$); rates are not matched. Fixed-code is an audit comparator. $^\ast$Independently trained Single-VQ; the first stage of trained RVQ yields MAE $0.6632$.}
    \label{tab:rebuttal_r1_reconstruction}
    \scriptsize
    \setlength{\tabcolsep}{3pt}
    \renewcommand{\arraystretch}{1.05}
    \begin{tabular}{@{}lcccc@{}}
        \toprule
        Metric & \shortstack{Fixed-code\\(audit)} & \shortstack{Single-VQ\\(1-layer)} & \shortstack{RVQ\\(2-layer, ours)} & \shortstack{Continuous\\VAE} \\
        \midrule
        Reconstruction MAE $\downarrow$ & 6.1252 & 0.5796$^\ast$ & \secondscore{0.1344} & \bestscore{0.04589} \\
        Reconstruction MSE $\downarrow$ & 71.2847 & 0.6486 & \secondscore{0.04715} & \bestscore{0.003935} \\
        \midrule
        Bitrate & 9 bits/step & 9 bits/step & 18 bits/step & Continuous latent \\
        Trainable parameters & 17,729 & 17,729 & 17,729 & 25,985 \\
        Codebook buffer & 32,768 & 32,768 & 65,536 & 0 \\
        Total parameters + buffer & 50,497 & 50,497 & 83,265 & 25,985 \\
        Peak inference memory & 0.751 GiB & 0.752 GiB & 0.833 GiB & 0.210 GiB \\
        Training time & 24.73 min & 24.57 min & 24.63 min & 24.52 min \\
        Inference throughput & 274,896/s & 226,861/s & 153,584/s & 665,651/s \\
        \bottomrule
    \end{tabular}
\end{table}
}

\newcommand{\tableContinuousVAEComparison}{%
\begin{table}[H]
    \centering
    \caption{Continuous-latent and tokenized forecasting ($\downarrow$). Top: MAE / MSE; bottom: sMAPE, MASE, OWA on successive lines. Each metric is ranked among the four oracle L2 columns only; history-only TOTEM is unranked.}
    \label{tab:rebuttal_r2_continuous_vae}
    \scriptsize
    \setlength{\tabcolsep}{2.5pt}
    \renewcommand{\arraystretch}{1.05}
    \begin{tabular}{@{}lccccc@{}}
        \toprule
        Dataset & \shortstack{VAE + Qwen\\L2 (oracle)} & \shortstack{VQ-Reg\\L2 (oracle)} & \shortstack{VQ-LLMTS\\L2 (oracle)} & \shortstack{TOTEM\\History only} & \shortstack{ChatTime\\L2 (oracle)} \\
        \midrule
        ETTh1 & 0.1417 / 0.0323 & \bestscore{0.1087} / \bestscore{0.0201} & \secondscore{0.1180} / \secondscore{0.0243} & 0.1364 / 0.0317 & 0.1385 / 0.0339 \\
        ETTh2 & 0.2301 / 0.0845 & \bestscore{0.1608} / \bestscore{0.0460} & \secondscore{0.1805} / \secondscore{0.0629} & 0.2095 / 0.0756 & 0.2601 / 0.1250 \\
        ETTm1 & \secondscore{0.0829} / \secondscore{0.0123} & \bestscore{0.0616} / \bestscore{0.0071} & 0.0941 / 0.0126 & 0.0819 / 0.0127 & 0.0847 / 0.0144 \\
        ETTm2 & 0.1683 / 0.0487 & \bestscore{0.0848} / \bestscore{0.0149} & \secondscore{0.0986} / \secondscore{0.0219} & 0.1260 / 0.0311 & 0.2037 / 0.1033 \\
        Electricity & \secondscore{0.2297} / \secondscore{0.0981} & \bestscore{0.2046} / \bestscore{0.0764} & 0.2298 / 0.1059 & 0.2143 / 0.0854 & 0.3111 / 0.2186 \\
        Weather & 0.0156 / 0.0006 & \bestscore{0.0103} / \bestscore{0.0003} & \secondscore{0.0133} / \secondscore{0.0004} & 0.0187 / 0.0008 & 0.0145 / 0.0006 \\
        Traffic & 0.2052 / 0.1382 & \secondscore{0.1663} / \bestscore{0.1031} & \bestscore{0.1342} / \secondscore{0.1194} & 0.2281 / 0.1490 & 0.3704 / 0.4269 \\
        ILI & 2.3246 / 8.8659 & \secondscore{1.9110} / \secondscore{6.7587} & \bestscore{1.2653} / \bestscore{4.3891} & 1.6937 / 6.7031 & 2.1493 / 10.9957 \\
        \bottomrule
    \end{tabular}

    \smallskip
    \begin{tabular}{@{}lccccc@{}}
        \toprule
        M4 & \shortstack{VAE + Qwen\\L2 (oracle)} & \shortstack{VQ-Reg\\L2 (oracle)} & \shortstack{VQ-LLMTS\\L2 (oracle)} & \shortstack{TOTEM\\History only} & \shortstack{ChatTime\\L2 (oracle)} \\
        \midrule
        Yearly & \shortstack{14.4580\\3.2518\\0.8513} & \shortstack{\bestscore{12.5648}\\\secondscore{2.7861}\\\bestscore{0.7349}} & \shortstack{\secondscore{13.1923}\\\bestscore{2.7331}\\\secondscore{0.7475}} & \shortstack{13.8814\\3.3300\\0.8430} & \shortstack{19.0484\\4.6653\\1.1686} \\
        \addlinespace[2pt]
        Quarterly & \shortstack{10.0798\\\secondscore{1.0625}\\\secondscore{0.8451}} & \shortstack{\bestscore{8.9807}\\\bestscore{0.9701}\\\bestscore{0.7615}} & \shortstack{11.2276\\1.1381\\0.9247} & \shortstack{7.8981\\0.9216\\0.6947} & \shortstack{\secondscore{9.5775}\\1.2233\\0.8811} \\
        \addlinespace[2pt]
        Monthly & \shortstack{11.2875\\\secondscore{0.7688}\\0.7524} & \shortstack{\secondscore{10.9303}\\\bestscore{0.7676}\\\bestscore{0.7397}} & \shortstack{16.9670\\1.2380\\1.1703} & \shortstack{8.9814\\0.6440\\0.6142} & \shortstack{\bestscore{10.4111}\\0.8069\\\secondscore{0.7410}} \\
        \addlinespace[2pt]
        Weekly & \shortstack{\secondscore{6.9453}\\\bestscore{1.7059}\\\secondscore{0.6853}} & \shortstack{\bestscore{6.6688}\\\secondscore{1.7700}\\\bestscore{0.6826}} & \shortstack{9.2290\\2.3424\\0.9254} & \shortstack{6.8395\\1.7502\\0.6879} & \shortstack{8.0307\\2.0194\\0.8011} \\
        \addlinespace[2pt]
        Daily & \shortstack{3.9172\\4.0716\\1.2642} & \shortstack{\bestscore{2.3370}\\\bestscore{2.3965}\\\bestscore{0.7492}} & \shortstack{3.7289\\4.1916\\1.2515} & \shortstack{2.4692\\2.6177\\0.8047} & \shortstack{\secondscore{2.6386}\\\secondscore{2.8574}\\\secondscore{0.8692}} \\
        \addlinespace[2pt]
        Hourly & \shortstack{15.3830\\1.9862\\0.7809} & \shortstack{16.6110\\3.6346\\1.2106} & \shortstack{\bestscore{14.1839}\\\bestscore{1.0451}\\\bestscore{0.6040}} & \shortstack{15.3606\\1.2315\\0.5943} & \shortstack{\secondscore{14.2013}\\\secondscore{1.4722}\\\secondscore{0.6317}} \\
        \midrule
        Wtd. avg. & \shortstack{\secondscore{11.4167}\\\secondscore{1.5584}\\\secondscore{0.8189}} & \shortstack{\bestscore{10.4833}\\\bestscore{1.3648}\\\bestscore{0.7460}} & \shortstack{14.1225\\1.6859\\1.0143} & \shortstack{9.5919\\1.4182\\0.6944} & \shortstack{11.8762\\1.8880\\0.8782} \\
        \bottomrule
    \end{tabular}
\end{table}
}

\newcommand{\tableContextSourceComparison}{%
\begin{table}[H]
    \centering
    \caption{History-only and oracle diagnostics ($\downarrow$). The three L0 columns report MAE / MSE on standard datasets and OWA on M4. The final Oracle Reg column reports L2 / L4 MAE on standard datasets and L2 / L4 OWA on M4. Red/blue rank the three L0 methods per metric; the oracle column is unranked.}
    \label{tab:rebuttal_r3_l0_oracle}
    \scriptsize
    \setlength{\tabcolsep}{3pt}
    \renewcommand{\arraystretch}{1.05}
    \begin{tabular}{@{}lcccc@{}}
        \toprule
        Dataset & \shortstack{No-VQ Qwen\\L0} & \shortstack{VQ-LLMTS\\L0} & \shortstack{VQ-Reg\\L0} & \shortstack{Oracle Reg\\L2 / L4\\(MAE or OWA)} \\
        \midrule
        ETTh1 & 0.1593 / 0.0452 & \bestscore{0.1324} / \bestscore{0.0323} & \secondscore{0.1354} / \secondscore{0.0324} & 0.1087 / 0.0903 \\
        ETTh2 & 0.2925 / 0.1622 & \secondscore{0.2043} / \secondscore{0.0842} & \bestscore{0.1873} / \bestscore{0.0631} & 0.1608 / 0.1424 \\
        ETTm1 & 0.1134 / 0.0259 & \secondscore{0.1109} / \secondscore{0.0175} & \bestscore{0.0755} / \bestscore{0.0113} & 0.0616 / 0.0479 \\
        ETTm2 & \secondscore{0.3141} / \secondscore{0.2204} & 0.4310 / 0.4374 & \bestscore{0.1014} / \bestscore{0.0230} & 0.0848 / 0.0693 \\
        Electricity & 0.3204 / 0.2931 & \secondscore{0.2318} / \secondscore{0.1072} & \bestscore{0.2094} / \bestscore{0.0792} & 0.2046 / 0.2012 \\
        Weather & 0.0189 / 0.0009 & \secondscore{0.0162} / \secondscore{0.0006} & \bestscore{0.0136} / \bestscore{0.0005} & 0.0103 / 0.0079 \\
        Traffic & 0.3222 / 0.4347 & \bestscore{0.1334} / \secondscore{0.1381} & \secondscore{0.1665} / \bestscore{0.1074} & 0.1663 / 0.1551 \\
        ILI & \secondscore{1.6674} / \secondscore{5.9906} & \bestscore{1.3391} / \bestscore{5.0300} & 2.0127 / 7.3987 & 1.9110 / 2.1045 \\
        \midrule
        M4 Yearly & 1.5125 & \secondscore{1.0202} & \bestscore{0.8791} & 0.7349 / 0.7004 \\
        M4 Quarterly & \secondscore{0.8719} & 1.3839 & \bestscore{0.8631} & 0.7615 / 0.6356 \\
        M4 Monthly & \secondscore{0.9877} & 1.8791 & \bestscore{0.8392} & 0.7397 / 0.6424 \\
        M4 Weekly & \secondscore{1.1518} & 1.2875 & \bestscore{0.7301} & 0.6826 / 0.5327 \\
        M4 Daily & \bestscore{1.0840} & 2.0034 & \secondscore{1.1850} & 0.7492 / 0.7478 \\
        M4 Hourly & \secondscore{0.6839} & \bestscore{0.6515} & 0.8769 & 1.2106 / 2.5761 \\
        \midrule
        M4 Weighted Avg. & \secondscore{1.0840} & 1.5608 & \bestscore{0.8685} & 0.7460 / 0.6662 \\
        \bottomrule
    \end{tabular}
\end{table}
}

\newcommand{\tablePredictedContextLevels}{%
\begin{table}[H]
    \centering
    \caption{History-predicted context across L0--L4 ($\downarrow$). Standard datasets report MAE / MSE; M4 cells stack sMAPE / MASE above OWA. Red/blue rank each metric across the five levels. All inputs are free of observed target-window information.}
    \label{tab:rebuttal_r4_patchtst_context}
    \scriptsize
    \setlength{\tabcolsep}{2.5pt}
    \renewcommand{\arraystretch}{1.05}
    \begin{tabular}{@{}lccccc@{}}
        \toprule
        Dataset & L0 & Pred. L1 & Pred. L2 & Pred. L3 & Pred. L4 \\
        \midrule
        ETTh1 & 0.1354 / 0.0324 & \secondscore{0.1328} / \secondscore{0.0307} & 0.1330 / 0.0314 & 0.1345 / 0.0324 & \bestscore{0.1309} / \bestscore{0.0303} \\
        ETTh2 & \bestscore{0.1873} / \bestscore{0.0631} & \secondscore{0.1881} / \secondscore{0.0648} & 0.1954 / 0.0702 & 0.1992 / 0.0714 & 0.1915 / 0.0670 \\
        ETTm1 & \bestscore{0.0755} / \bestscore{0.0113} & 0.0765 / 0.0115 & 0.0768 / 0.0116 & 0.0764 / \secondscore{0.0114} & \secondscore{0.0757} / \secondscore{0.0114} \\
        ETTm2 & 0.1014 / \secondscore{0.0230} & \secondscore{0.1009} / \bestscore{0.0225} & 0.1014 / 0.0231 & 0.1024 / 0.0236 & \bestscore{0.1003} / \bestscore{0.0225} \\
        Electricity & \bestscore{0.2094} / \bestscore{0.0792} & 0.2129 / 0.0817 & 0.2120 / 0.0818 & \secondscore{0.2101} / \secondscore{0.0800} & 0.2156 / 0.0845 \\
        Weather & \bestscore{0.0136} / \bestscore{0.0005} & 0.0139 / \bestscore{0.0005} & \secondscore{0.0137} / \bestscore{0.0005} & 0.0139 / \secondscore{0.0006} & 0.0140 / \bestscore{0.0005} \\
        Traffic & \bestscore{0.1665} / \bestscore{0.1074} & 0.1688 / \secondscore{0.1081} & 0.1694 / 0.1094 & \secondscore{0.1682} / 0.1100 & 0.1705 / 0.1098 \\
        ILI & 2.0127 / 7.3987 & 2.0209 / \bestscore{7.1165} & \bestscore{1.9587} / 7.3173 & \secondscore{1.9650} / \secondscore{7.1375} & 2.0570 / 7.4634 \\
        \midrule
        M4 Yearly & \threemetrics{\bestscore{15.0238}}{\bestscore{3.3347}}{\bestscore{0.8791}} & \threemetrics{16.8840}{3.7827}{0.9923} & \threemetrics{\secondscore{16.3891}}{3.6745}{0.9636} & \threemetrics{16.4108}{\secondscore{3.6208}}{\secondscore{0.9576}} & \threemetrics{17.4049}{3.8706}{1.0194} \\
        M4 Quarterly & \threemetrics{9.9979}{1.1220}{0.8631} & \threemetrics{10.2969}{1.1472}{0.8859} & \threemetrics{\secondscore{9.8748}}{\secondscore{1.0942}}{\secondscore{0.8474}} & \threemetrics{\bestscore{9.4666}}{\bestscore{1.0520}}{\bestscore{0.8135}} & \threemetrics{9.9585}{1.0979}{0.8525} \\
        M4 Monthly & \threemetrics{12.1906}{0.8857}{0.8392} & \threemetrics{\secondscore{12.1478}}{\secondscore{0.8640}}{\secondscore{0.8273}} & \threemetrics{\bestscore{11.2674}}{\bestscore{0.8056}}{\bestscore{0.7694}} & \threemetrics{12.2781}{0.8803}{0.8396} & \threemetrics{12.7605}{0.9029}{0.8668} \\
        M4 Weekly & \threemetrics{\secondscore{7.4203}}{\secondscore{1.8115}}{\secondscore{0.7301}} & \threemetrics{7.5761}{2.1053}{0.7931} & \threemetrics{\bestscore{7.1949}}{\bestscore{1.7264}}{\bestscore{0.7023}} & \threemetrics{7.4976}{1.9179}{0.7540} & \threemetrics{8.3396}{2.2299}{0.8567} \\
        M4 Daily & \threemetrics{3.5834}{3.9107}{1.1850} & \threemetrics{\bestscore{2.9505}}{\bestscore{3.1224}}{\bestscore{0.9607}} & \threemetrics{3.4735}{3.7280}{1.1390} & \threemetrics{3.3328}{3.6496}{1.1041} & \threemetrics{\secondscore{3.0346}}{\secondscore{3.2101}}{\secondscore{0.9879}} \\
        M4 Hourly & \threemetrics{\secondscore{14.9595}}{2.4081}{0.8769} & \threemetrics{56.0264}{42.4586}{11.5306} & \threemetrics{15.4832}{\secondscore{2.2148}}{\secondscore{0.8391}} & \threemetrics{\bestscore{14.6706}}{\bestscore{2.1179}}{\bestscore{0.7998}} & \threemetrics{94.1919}{105.5229}{27.8049} \\
        \midrule
        M4 Wtd. OWA & \secondscore{0.8685} & 0.9291 & \bestscore{0.8485} & 0.8712 & 1.0151 \\
        \bottomrule
    \end{tabular}
\end{table}
}

\newcommand{\tableOracleTextPerturbation}{%
\begingroup
\scriptsize
\setlength{\tabcolsep}{1.5pt}
\renewcommand{\arraystretch}{1.03}
\setlength{\LTpre}{8pt}
\setlength{\LTpost}{8pt}
\setlength{\LTcapwidth}{\textwidth}
\begin{longtable}{@{}llcccccccc@{}}
\caption{Fixed-weight oracle text perturbation on all 14 datasets. Standard datasets: MAE; M4: OWA ($\downarrow$). Red/blue mark the best and second-best levels only within the four unperturbed L1--L4 results for each head and dataset; perturbations remain unranked. All 560 scores are retained.}
\label{tab:rebuttal_r5_text_noise}\\
\toprule
Dataset & Text condition & \multicolumn{4}{c}{VQ-LLMTS-Reg} & \multicolumn{4}{c}{VQ-LLMTS (Gen)} \\
\cmidrule(lr){3-6}\cmidrule(lr){7-10}
 & & L1 & L2 & L3 & L4 & L1 & L2 & L3 & L4 \\
\midrule
\endfirsthead
\multicolumn{10}{l}{\textbf{Table~\thetable\ continued: fixed-weight oracle text perturbation}}\\
\toprule
Dataset & Text condition & \multicolumn{4}{c}{VQ-LLMTS-Reg} & \multicolumn{4}{c}{VQ-LLMTS (Gen)} \\
\cmidrule(lr){3-6}\cmidrule(lr){7-10}
 & & L1 & L2 & L3 & L4 & L1 & L2 & L3 & L4 \\
\midrule
\endhead
\midrule
\multicolumn{10}{r}{Continued on the next page}\\
\endfoot
\bottomrule
\endlastfoot
\multirow{5}{*}{ETTh1 (MAE)} & Unperturbed & 0.1222 & 0.1087 & \secondscore{0.1037} & \bestscore{0.090262} & 0.1211 & 0.1180 & \secondscore{0.1123} & \bestscore{0.1001} \\*
 & Trend flip & 0.1870 & 0.1582 & 0.1942 & 0.1634 & 0.1389 & 0.1394 & 0.1432 & 0.1341 \\*
 & Extrema noise & 0.1222 & 0.1311 & 0.1122 & 0.1057 & 0.1211 & 0.1259 & 0.1174 & 0.1041 \\*
 & Segment noise & 0.1222 & 0.1087 & 0.1340 & 0.1296 & 0.1211 & 0.1180 & 0.1189 & 0.1252 \\*
 & Combined noise & 0.1870 & 0.1831 & 0.1631 & 0.1647 & 0.1389 & 0.1495 & 0.1409 & 0.1427 \\
\addlinespace[1pt]
\multirow{5}{*}{ETTh2 (MAE)} & Unperturbed & 0.1721 & 0.1608 & \secondscore{0.1524} & \bestscore{0.1424} & 0.1975 & \bestscore{0.1805} & \secondscore{0.1807} & 0.2517 \\*
 & Trend flip & 0.2749 & 0.2594 & 0.3069 & 0.3482 & 0.2360 & 0.2174 & 0.2201 & 0.4213 \\*
 & Extrema noise & 0.1721 & 0.2221 & 0.1920 & 0.1726 & 0.1975 & 0.2077 & 0.2063 & 0.3536 \\*
 & Segment noise & 0.1721 & 0.1608 & 0.1948 & 0.2422 & 0.1975 & 0.1805 & 0.1848 & 0.3453 \\*
 & Combined noise & 0.2749 & 0.3038 & 0.2920 & 0.3164 & 0.2360 & 0.2386 & 0.2407 & 0.4416 \\
\addlinespace[1pt]
\multirow{5}{*}{ETTm1 (MAE)} & Unperturbed & 0.067212 & 0.061600 & \secondscore{0.058469} & \bestscore{0.047883} & 0.1040 & 0.094100 & \secondscore{0.087149} & \bestscore{0.063753} \\*
 & Trend flip & 0.1274 & 0.0929 & 0.1247 & 0.0777 & 0.1272 & 0.1124 & 0.1228 & 0.0851 \\*
 & Extrema noise & 0.067212 & 0.0754 & 0.0596 & 0.0500 & 0.1040 & 0.0985 & 0.0902 & 0.0657 \\*
 & Segment noise & 0.067212 & 0.061600 & 0.0742 & 0.0781 & 0.1040 & 0.094100 & 0.0964 & 0.0850 \\*
 & Combined noise & 0.1274 & 0.1084 & 0.0939 & 0.0939 & 0.1272 & 0.1202 & 0.1088 & 0.0998 \\
\addlinespace[1pt]
\multirow{5}{*}{ETTm2 (MAE)} & Unperturbed & 0.092855 & 0.084800 & \secondscore{0.080481} & \bestscore{0.069307} & 0.1062 & 0.098600 & \secondscore{0.091402} & \bestscore{0.070339} \\*
 & Trend flip & 0.1849 & 0.2327 & 0.3317 & 0.2775 & 0.1537 & 0.1433 & 0.1981 & 0.2344 \\*
 & Extrema noise & 0.092855 & 0.1162 & 0.0867 & 0.0833 & 0.1062 & 0.1119 & 0.1058 & 0.0821 \\*
 & Segment noise & 0.092855 & 0.084800 & 0.1865 & 0.1790 & 0.1062 & 0.098600 & 0.1400 & 0.1533 \\*
 & Combined noise & 0.2562 & 0.2635 & 0.1837 & 0.2207 & 0.1537 & 0.1521 & 0.1480 & 0.2136 \\
\addlinespace[1pt]
\multirow{5}{*}{Electricity (MAE)} & Unperturbed & 0.2072 & \secondscore{0.2046} & 0.2061 & \bestscore{0.2012} & \secondscore{0.2295} & 0.2298 & \bestscore{0.2269} & 0.2300 \\*
 & Trend flip & 0.2186 & 0.2183 & 0.2253 & 0.2502 & 0.2313 & 0.2315 & 0.2285 & 0.2310 \\*
 & Extrema noise & 0.2072 & 0.2202 & 0.2208 & 0.2110 & 0.2295 & 0.2353 & 0.2310 & 0.2341 \\*
 & Segment noise & 0.2072 & 0.2046 & 0.2078 & 0.2690 & 0.2295 & 0.2298 & 0.2270 & 0.2292 \\*
 & Combined noise & 0.2186 & 0.2326 & 0.2370 & 0.2994 & 0.2313 & 0.2362 & 0.2325 & 0.2351 \\
\addlinespace[1pt]
\multirow{5}{*}{Weather (MAE)} & Unperturbed & 0.011243 & 0.010300 & \secondscore{0.009675} & \bestscore{0.007933} & 0.014629 & 0.013300 & \secondscore{0.013126} & \bestscore{0.009571} \\*
 & Trend flip & 0.0217 & 0.0165 & 0.0219 & 0.0181 & 0.0186 & 0.0170 & 0.0183 & 0.0149 \\*
 & Extrema noise & 0.011243 & 0.0125 & 0.0099 & 0.0082 & 0.014629 & 0.0146 & 0.0172 & 0.0106 \\*
 & Segment noise & 0.011243 & 0.010300 & 0.0135 & 0.0137 & 0.014629 & 0.013300 & 0.0158 & 0.0136 \\*
 & Combined noise & 0.0217 & 0.0190 & 0.0153 & 0.0147 & 0.0186 & 0.0190 & 0.0169 & 0.0159 \\
\addlinespace[1pt]
\multirow{5}{*}{Traffic (MAE)} & Unperturbed & 0.1672 & 0.1663 & \secondscore{0.1608} & \bestscore{0.1551} & 0.1343 & \secondscore{0.1342} & 0.1354 & \bestscore{0.1308} \\*
 & Trend flip & 0.2094 & 0.2106 & 0.2207 & 0.2503 & 0.1299 & 0.1394 & 0.1324 & 0.1321 \\*
 & Extrema noise & 0.1672 & 0.2050 & 0.1908 & 0.1715 & 0.1343 & 0.1368 & 0.1354 & 0.1314 \\*
 & Segment noise & 0.1672 & 0.1663 & 0.1704 & 0.2508 & 0.1343 & 0.1342 & 0.1316 & 0.1307 \\*
 & Combined noise & 0.2094 & 0.2433 & 0.2424 & 0.2918 & 0.1299 & 0.1390 & 0.1349 & 0.1326 \\
\addlinespace[1pt]
\multirow{5}{*}{ILI (MAE)} & Unperturbed & 2.1505 & \bestscore{1.9110} & \secondscore{2.0067} & 2.1045 & 1.3450 & \bestscore{1.2653} & \secondscore{1.2953} & 1.3061 \\*
 & Trend flip & 2.6443 & 2.2000 & 2.2624 & 2.4069 & 1.4822 & 1.3869 & 1.4837 & 1.5080 \\*
 & Extrema noise & 2.1505 & 2.1274 & 2.1872 & 2.1808 & 1.3450 & 1.4992 & 1.5146 & 1.6042 \\*
 & Segment noise & 2.1505 & 1.9110 & 1.9995 & 2.0732 & 1.3450 & 1.2653 & 1.3188 & 1.3292 \\*
 & Combined noise & 2.6443 & 2.4499 & 2.5013 & 2.5439 & 1.4822 & 1.6073 & 1.5823 & 1.6830 \\
\addlinespace[1pt]
\multirow{5}{*}{M4 Yearly (OWA)} & Unperturbed & 0.7661 & 0.7349 & \secondscore{0.7336} & \bestscore{0.7004} & 0.8813 & 0.7475 & \secondscore{0.7052} & \bestscore{0.6460} \\*
 & Trend flip & 1.2870 & 1.1146 & 1.3571 & 0.9716 & 1.2210 & 0.9016 & 0.8894 & 0.6497 \\*
 & Extrema noise & 0.7661 & 0.7662 & 0.7157 & 0.6851 & 0.8813 & 0.8195 & 0.7525 & 0.6489 \\*
 & Segment noise & 0.7661 & 0.7349 & 0.9829 & 0.8264 & 0.8813 & 0.7475 & 0.7624 & 0.8870 \\*
 & Combined noise & 1.2870 & 1.2383 & 0.9816 & 0.9417 & 1.2210 & 1.0038 & 0.9160 & 0.9527 \\
\addlinespace[1pt]
\multirow{5}{*}{M4 Quarterly (OWA)} & Unperturbed & 0.7577 & 0.7615 & \secondscore{0.6911} & \bestscore{0.6356} & 1.1226 & 0.9247 & \secondscore{0.8314} & \bestscore{0.6588} \\*
 & Trend flip & 1.0674 & 0.9421 & 0.9212 & 0.8611 & 1.4527 & 0.9961 & 1.0707 & 0.9231 \\*
 & Extrema noise & 0.7577 & 0.7608 & 0.6963 & 0.6580 & 1.1226 & 0.9490 & 0.8533 & 0.6869 \\*
 & Segment noise & 0.7577 & 0.7615 & 0.8158 & 0.7639 & 1.1226 & 0.9247 & 0.9050 & 0.9374 \\*
 & Combined noise & 1.0674 & 0.9418 & 0.8039 & 0.7770 & 1.4527 & 1.1133 & 1.0148 & 1.0453 \\
\addlinespace[1pt]
\multirow{5}{*}{M4 Monthly (OWA)} & Unperturbed & 0.6664 & 0.7397 & \bestscore{0.5888} & \secondscore{0.6424} & 1.5077 & 1.1703 & \secondscore{1.0663} & \bestscore{0.7340} \\*
 & Trend flip & 0.9573 & 1.0644 & 0.8896 & 0.7895 & 1.7438 & 1.2237 & 1.2076 & 0.9582 \\*
 & Extrema noise & 0.6664 & 0.7400 & 0.6014 & 0.6816 & 1.5077 & 1.1475 & 1.0246 & 0.7329 \\*
 & Segment noise & 0.6664 & 0.7397 & 0.6702 & 0.6722 & 1.5077 & 1.1703 & 1.0829 & 1.0176 \\*
 & Combined noise & 0.9573 & 1.0649 & 0.8363 & 0.8185 & 1.7438 & 1.3284 & 1.1937 & 1.1451 \\
\addlinespace[1pt]
\multirow{5}{*}{M4 Weekly (OWA)} & Unperturbed & 0.6838 & 0.6826 & \secondscore{0.5491} & \bestscore{0.5327} & 1.1162 & 0.9254 & \secondscore{0.8435} & \bestscore{0.6685} \\*
 & Trend flip & 0.9276 & 0.9417 & 0.8572 & 0.8563 & 1.3780 & 1.0470 & 1.1174 & 0.9798 \\*
 & Extrema noise & 0.6838 & 0.6820 & 0.5820 & 0.5871 & 1.1162 & 0.9962 & 0.9244 & 0.7245 \\*
 & Segment noise & 0.6838 & 0.6826 & 0.6864 & 0.7291 & 1.1162 & 0.9254 & 0.9740 & 0.9605 \\*
 & Combined noise & 0.9276 & 0.9426 & 0.7045 & 0.7143 & 1.3780 & 1.2141 & 1.1074 & 1.0836 \\
\addlinespace[1pt]
\multirow{5}{*}{M4 Daily (OWA)} & Unperturbed & \bestscore{0.6515} & 0.7492 & \secondscore{0.6555} & 0.7478 & 1.5439 & 1.2515 & \secondscore{1.1792} & \bestscore{0.9025} \\*
 & Trend flip & 1.1276 & 1.0217 & 1.1145 & 1.1376 & 2.0272 & 1.6569 & 1.7546 & 1.4652 \\*
 & Extrema noise & 0.6515 & 0.7922 & 0.6609 & 0.7854 & 1.5439 & 1.1829 & 1.1095 & 0.8967 \\*
 & Segment noise & 0.6515 & 0.7492 & 0.7398 & 0.7480 & 1.5439 & 1.2515 & 1.2082 & 1.1522 \\*
 & Combined noise & 1.1276 & 1.1310 & 1.0336 & 1.1271 & 2.0272 & 1.6699 & 1.5023 & 1.2727 \\
\addlinespace[1pt]
\multirow{5}{*}{M4 Hourly (OWA)} & Unperturbed & \bestscore{0.8805} & \secondscore{1.2106} & 2.6601 & 2.5761 & 0.6317 & \bestscore{0.6040} & \secondscore{0.6053} & 0.6170 \\*
 & Trend flip & 0.8819 & 1.2064 & 2.6611 & 2.5760 & 0.6627 & 0.6359 & 0.6292 & 0.6606 \\*
 & Extrema noise & 0.8805 & 1.2070 & 2.6622 & 2.5768 & 0.6317 & 0.6175 & 0.6190 & 0.6182 \\*
 & Segment noise & 0.8805 & 1.2106 & 2.6604 & 2.5768 & 0.6317 & 0.6040 & 0.6132 & 0.6427 \\*
 & Combined noise & 0.8819 & 1.2038 & 2.6593 & 2.5795 & 0.6627 & 0.6465 & 0.6447 & 0.6593 \\
\end{longtable}
\endgroup
\endgroup
}


The complete benchmark comparisons remain in main Tables~\ref{tab:univariate_forecast} and~\ref{tab:m4_benchmark}, with oracle target-derived conditioning separated from the other results. This appendix gives the supporting reconstruction, representation, context-source, perturbation, and retail studies. Each table appears with the corresponding protocol and analysis; the complete benchmark is not repeated here.

\paragraph{Context-level notation.}
\label{app:context_notation}
Throughout the appendix, L0 denotes no forecast-period description. L1 describes direction, L2 adds shape and coarse extrema locations, L3 adds coarse level transitions, and L4 adds six-segment relative levels and exact extrema positions. These levels describe context detail, not different training objectives. Appendix~\ref{app:context_construction} gives the corresponding construction and normalization protocol.

\subsubsection{Trainable Parameters and Comparator Boundaries}
\label{app:adaptation_scope}
Stage II uses Qwen2.5-1.5B-Instruct with frozen original backbone weights and trainable LoRA adapters. Rank $16$, alpha $32$, dropout $0.05$, and target modules \texttt{q\_proj}, \texttt{k\_proj}, \texttt{v\_proj}, \texttt{o\_proj}, \texttt{gate\_proj}, \texttt{up\_proj}, and \texttt{down\_proj} define the adapter configuration. The temporal projector and expanded \texttt{lm\_head} are updated during generative alignment. VQ-LLMTS-Reg continues adaptation of LoRA and the temporal projector with a newly initialized, horizon-specific regression head. Keeping the original weight tensors frozen therefore does not make either model a fully frozen LLM.

The pretrained no-VQ Qwen control also updates LoRA. Continuous VAE + Qwen2.5 freezes its VAE encoder/decoder and updates LoRA, a latent-to-LLM projection, and a latent-output head. Its projected continuous history follows the textual prompt; predicted latent vectors are decoded to numerical forecasts. The training loss adds $0.1$ times latent MSE to a numerical forecast loss: masked MSE for standard datasets and a symmetric absolute-percentage loss for M4. The script defaults are one epoch, batch size $8$, learning rate $2\times10^{-4}$, seed $2021$, and cosine scheduling with $0.03$ warmup. These are comparator-specific defaults, not a claim that every original baseline has the same budget.

The discrete and continuous comparators share a Qwen backbone and L2 text source, but differ in representation, output pathway, objective, and initialization. The results provide supporting system-level evidence, not strict isolation of discrete alignment. External methods likewise retain their own training or inference protocols; ChatTime uses its official zero-shot forecasting interface, whereas Reg receives task adaptation. No LoRA-off/on factorial experiment or same-Qwen, same-head, independently aligned Single-VQ versus RVQ downstream forecasting experiment is reported. TOTEM is an external method, not a substitute for the latter ablation.

\subsubsection{Reconstruction Protocol and Cost}
\label{app:reconstruction_comparators}
Table~\ref{tab:rebuttal_r1_reconstruction} reports the existing $100{,}000$-train/$10{,}000$-test synthetic comparison with sequence length $100$, latent dimension $64$, $K=512$, and $500$ epochs. Single-VQ is trained independently; the first-codebook-only value $0.6632$ instead comes from truncating the trained two-stage RVQ at reconstruction time. These are different tests. The continuous VAE uses a small KL penalty and deterministic posterior-mean reconstruction at evaluation. The archived fixed-code comparator, originally labeled ``fixed-bin,'' uses a fixed latent codebook in the common encoder/decoder audit. It is not a reconstruction benchmark of ChatTime's official scalar min--max tokenizer and should not be interpreted as such.

RVQ and Single-VQ each have $17{,}729$ trainable encoder/decoder parameters, but codebook buffers contain $65{,}536$ versus $32{,}768$ entries and nominal rates are $18$ versus $9$ bits per step. Equal trainable counts therefore do not imply equal capacity or compute. RVQ reduces MAE by $76.8\%$ and MSE by $92.7\%$ relative to Single-VQ, while increasing peak memory from $0.752$ to $0.833$ GiB and reducing reported throughput from $226{,}861$ to $153{,}584$ sequences/s. These timings characterize tokenizer reconstruction, not full-LLM inference, and cannot establish hardware-normalized efficiency against external forecasting systems. The raw continuous-latent reconstruction error is lower, but its downstream Reg comparator is worse on $13/14$ datasets using MAE for standard datasets and OWA for M4. M4 Hourly is the exception.

\tableReconstructionComparison

\subsubsection{Continuous-Latent Downstream Comparison}
\label{app:continuous_downstream}
Table~\ref{tab:rebuttal_r2_continuous_vae} compares the continuous-latent and discrete-token forecasters under oracle L2 text. TOTEM is shown as a history-only external comparator and is excluded from the oracle-only rankings. Standard datasets report MAE/MSE and M4 reports sMAPE, MASE, and OWA.

\tableContinuousVAEComparison

\subsubsection{Context Levels and Construction}
\label{app:context_construction}
We now detail the context construction summarized above. L0 retains the numerical history and history-derived descriptions but removes all forecast-period text. Oracle L1--L4 construct the level-specific descriptions from the observed target window and therefore contain privileged future information even when numerical target values are withheld.

The selected UTSD-1G dataset contains $68{,}679$ univariate series and approximately $121.79$ million time points. Pretraining windows have a 96-point history and a 7--28-step horizon. Rule-based history and forecast-period descriptions are constructed from the observed input and target windows, respectively. For Experiments A and B, the pretrained configurations receive qualitative forecast-period descriptions without numerical target values. The same target-derived description protocol is used for the ETTh1 context-detail study (Appendix~\ref{app:granularity}); its previously reported VQ-LLMTS L2 result matches Experiment A, while the LLM-SFT and VQ-LLMTS-Reg L2 entries there use their corresponding Experiment A results.

For the history-derived description, let $H=(h_1,\ldots,h_{96})$ be the lookback window and define $s_H=\max(\operatorname{std}(H),\max(H)-\min(H),10^{-12})$. The overall trend is determined from $(h_{96}-h_1)/s_H$, with thresholds $+0.15$ and $-0.15$. Recent dynamics compare means of the last 24 points and the preceding 24 points, normalized by $s_H$; local variability is the standard deviation of first differences in the last 24 points, also normalized by $s_H$ (thresholds $0.03$ and $0.12$). The prompt additionally describes the lag in $[4,48]$ with maximum autocorrelation (strong at $\geq0.75$, moderate at $\geq0.45$) and compares the latest 24-point mean with the full-history mean using the same $\pm0.15$ trend thresholds.

For the future-derived description, let $F=(f_1,\ldots,f_n)$ be the target window and define $s_F=\max(|\operatorname{mean}(F)|,\max(F)-\min(F),10^{-12})$. The overall direction is classified by $(f_n-f_1)/s_F$ using thresholds $\pm0.12$. The prompt describes monotonicity when at least 80\% of first differences share a sign; otherwise, it describes fluctuations using $\operatorname{std}(\Delta F)/s_F$, with $0.03$ as the mild-fluctuation threshold. When the range is nonzero and this volatility exceeds $0.03$, the locations of the minimum and maximum are described as early, midway, or late in the horizon. These qualitative descriptions accompany the numerical history and forecasting instruction, not the numerical target sequence.

For the ETTh1 experiments, we use the OT channel with a 96-step history and a 28-step horizon, yielding 8,517/2,853/2,853 train/validation/test windows. Experiment A uses the same fixed horizon across all eight datasets, while M4 follows its official frequency-specific horizons (Table~\ref{tab:m4_stats}), including 48 steps for Hourly. Global standardization uses only the training partition. Each sample is then normalized using statistics of its standardized history; validation and test normalization uses history only, without fitting target values. UTSD-1G pretraining instead retains original-scale values.

\subsubsection{Predicted Context and Leakage-Free Forecasts}
\label{app:predicted_context}
Predicted L1--L4 apply the rule-based descriptions defined above to PatchTST forecasts generated using only observed history. Chronological splits, validation-based checkpoint selection, and history-only scaling prevent use of observed test targets in these inputs. Thus, these predicted-context results differ from the oracle target-derived diagnostics.

Tables~\ref{tab:rebuttal_r3_l0_oracle} and~\ref{tab:rebuttal_r4_patchtst_context} report the existing full dataset results. L0 Reg improves on the no-VQ control on $11/14$ datasets under MAE/OWA, not $13/14$. Taking the better of VQ-LLMTS and Reg after observing each dataset would give $13/14$, but is post-hoc head selection and is not reported as one deployable method. Predicted L2 improves both MAE and MSE on ETTh1 and ILI; ETTm2 MAE ties at displayed precision while MSE worsens. It improves five M4 groups but not Yearly. Weighted OWA $0.8485$ is lower than all 15 original baseline values, but not the added TOTEM result $0.6944$. Tables~\ref{tab:rebuttal_zero_leakage_m4} and~\ref{tab:rebuttal_r2_continuous_vae} explicitly preserve this distinction.

\tableContextSourceComparison
\tablePredictedContextLevels

\subsubsection{Fixed-Weight L1--L4 Text Perturbation}
\label{app:text_perturbation}
Table~\ref{tab:rebuttal_r5_text_noise} retains all $14$ datasets, four text levels, and five conditions for both VQ-LLMTS and Reg. Within each level, the oracle-adapted weights, history windows, and numerical targets remain fixed; only evaluation text changes. Unperturbed text is target-derived. Trend flip reverses the direction cue, extrema noise perturbs extrema-location cues, segment noise perturbs segment-level information, and combined noise applies all three. A perturbation can be inactive when the corresponding cue is absent, such as segment cues at L1/L2. Across-level entries should not be interpreted as a single input-matched causal estimate when their oracle adaptations differ.

Unperturbed L4 has lower error than L2 on $12/14$ datasets for Reg and $10/14$ for VQ-LLMTS, with median L4/L2 error ratios $0.8770$ for Reg and $0.7853$ for VQ-LLMTS, respectively. The history-only/oracle diagnostic additionally reports series-count-weighted oracle-L4 Reg OWA $0.6662$, compared with $0.7460$ at oracle L2; the poor Hourly result remains visible in the full dataset matrix. At L4, trend flip increases error on $13/14$ for Reg and $14/14$ for VQ-LLMTS; combined noise increases error on all $14$ for both. These are dataset counts from displayed MAE/OWA, not statistical significance tests. Finer detail helps only when it is accurate and the model uses it. Predicted-context L2 is best in the reported aggregate M4 comparison, but should not be treated as universally optimal or selected using test targets for a new deployment.

The existing Hourly diagnostics report correlation $0.9139$ between the two daily cycles in a $48$-step window and linear-trend $R^2=0.0811$. Oracle-L4 Reg OWA is $2.5761$, compared with $2.5760$, $2.5768$, and $2.5768$ for trend, extrema, and segment noise. VQ-LLMTS changes from $0.6170$ to $0.6606$ under trend flip and $0.6593$ under combined noise. These observations show head-specific context sensitivity, not a proven causal explanation of the failure. ILI has $167$ test windows and a reported spike-to-mean-absolute-deviation ratio $3.1722$. Reg L4 MAE $2.1045$ is worse than L2 $1.9110$; its trend/extrema/segment perturbation values are $2.4069$, $2.1808$, and $2.0732$. Thus, the marginal value of fine-grained cues is non-monotonic, particularly in the presence of local peaks.

\tableOracleTextPerturbation

\subsubsection{Retail Forecasting with Operational Context}
\label{app:retail_case}
The existing anonymized retail test uses $35$ days of sales history and textual anticipated peak/valley and store-event information over a $24$-day 2026 Spring/Lantern Festival evaluation. The comparator is a production Transformer with holiday covariates. Table~\ref{tab:rebuttal_r6_retail} preserves the overall and festival-specific $1-\mathrm{WMAPE}$ scores. For nonnegative sales with a positive total target, $\mathrm{WMAPE}=\sum_{i,t}|y_{i,t}-\hat y_{i,t}|/\sum_{i,t}|y_{i,t}|$; the reported accuracy is one minus this ratio.

The aggregate gain is $6.47$ percentage points, with $12.32$ and $6.75$ points in the two festival subsets. Operational context is intended to be available before prediction rather than derived from the evaluated sales targets. However, the available supplementary record does not establish an input-matched ablation, sample counts, a confidence interval, or an independently timestamped prompt-provenance audit. We therefore present this as an anonymized system-level case study, not proof of general deployment superiority or isolated text benefit. We do not infer any of those missing details from the aggregate scores.

\subsection{Dataset}
\label{Data_set}
\subsubsection{VQ Hybrid Time-Series Data Generation}
\label{VQ_Dataset}
We train the RVQ codebooks on signals sampled from a generalized hybrid generator that varies temporal structure, numerical scale, and observation noise:
\begin{enumerate}
    \item \textbf{Pattern Diversity:} Eight generation modes cover trends, oscillations, stochastic dynamics, and sparse events.
    \item \textbf{Dynamic Amplitude Scaling:} The positive scale parameter $S$ controls signal magnitudes (e.g., $S$ between $100$ and $10{,}000$), exposing the codebooks to a broad numerical range.
    \item \textbf{Noise Robustness:} Additive Gaussian noise and high-frequency perturbations model measurement variability.
\end{enumerate}

\paragraph{Generative Modes}
Table~\ref{tab:generative_modes} summarizes the eight generation modes and their parameterizations.

\begin{figure}[htbp]
    \centering
    \includegraphics[width=\textwidth]{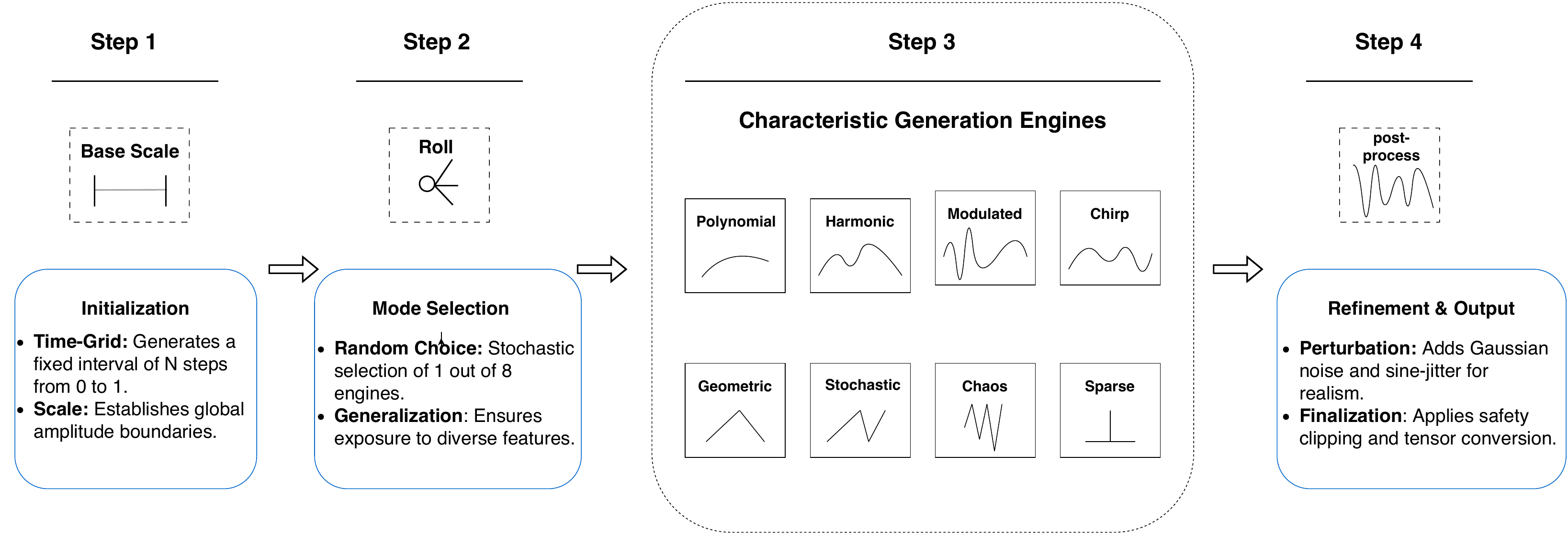} 
    \caption{Overview of the synthetic data generation framework for VQ codebook training, where eight fundamental temporal pattern functions are combined to construct a controllable synthetic dataset with diverse signal patterns.}
    \label{fig:VQ_dataset}
\end{figure}

\begin{table}[htbp]
\centering
\caption{Mathematical Formulations of Time-Series Generative Modes}
\label{tab:generative_modes}
\small
\begin{tabularx}{\textwidth}{l >{\raggedright\arraybackslash}p{4.8cm} X}
    \toprule
    \textbf{Name} & \textbf{Mathematical Description} & \textbf{Key Parameter Descriptions} \\ \midrule
    Polynomial Trend & $\displaystyle x(t)=a_0 \cdot 1.5St^3 + a_1 \cdot 1.0St^2 + a_2 \cdot 1.0St + b$ & $a_i \sim U(-1,1)$, $b \sim U(-0.5S, 0.5S)$. \\ \addlinespace
    Harmonic & $\displaystyle x(t)=1.5 \cdot \frac{1}{\sqrt{N}} \sum_{k=1}^{N} A_k \sin(2\pi f_k t + \phi_k)$ & $N \sim U\{1, \dots, 9\}$, $A_k \sim U(0.05S, 0.5S)$, $f_k \sim U(1, 15)$, $\phi_k \sim U(0, 2\pi)$.  \\ \addlinespace
    AM Oscillation & $\displaystyle x(t) = \sin(2\pi f_c t) \cdot S \cdot \sin(2\pi f_e t)$ & $f_c \sim U(20, 45)$, $f_e \sim U(1, 5)$. \\ \addlinespace
    Chirp Signal & $\displaystyle x(t) = 0.8S \cdot \sin(2\pi (f_s t + \frac{1}{2} k t^2))$ & $f_s \sim U(1, 5)$, $f_e \sim U(10, 30)$, $k = f_e - f_s$.  \\ \addlinespace
    Geometric & $\displaystyle x(t) = 0.8S \cdot g(2\pi ft + \phi)$ & $f \sim U(2, 10)$, $\phi \sim U(0, 2\pi)$. \\ \addlinespace
    Random Walk & $\displaystyle x(t) = \text{Stretch}[\sum \xi_i - P_{linear}(\sum \xi_i)]$ & $\xi_i \sim N(0, (0.05S)^2)$ \\ \addlinespace
    Logistic Chaos & $\displaystyle x_{t+1}=rx_t(1-x_t)$ \newline $\displaystyle x(t)=1.6S \cdot (x_{t+10}-0.5)$ & $r \sim U(3.6, 4.0)$, $x_0 \sim U(0, 1)$. \\ \addlinespace
    Sparse Pulses & $\displaystyle x(t) = \epsilon_t + \sum_i v_i\,\mathbf{1}_{\{t=t_i\}}$ & $\epsilon_t \sim N(0, (0.02S)^2)$, $v_i \in \{\pm S, \pm 0.8S\}$. \\ \bottomrule
\end{tabularx}
\end{table}

\paragraph{Post-processing Pipeline}
Each base sequence $x_{\mathrm{base}}(t)$ undergoes the following post-processing steps to obtain $x_{\mathrm{final}}(t)$:

\begin{enumerate}
    \item \textbf{High-frequency Noise Injection:} With a 20\% probability, high-frequency noise is injected: $x_1(t) = x_{\mathrm{base}}(t) + 0.3S \cdot \sin(2\pi \cdot 40 \cdot t)$.
    \item \textbf{Additive Gaussian Noise:} Additive noise is introduced via $x_2(t) = x_1(t) + \eta_t$, where $\eta_t \sim \mathcal{N}(0, \sigma^2)$, $\sigma = 0.02S u$, and $u \sim U(0.1, 2.0)$.
    \item \textbf{Safety Clipping:} To maintain numerical stability, sequences are clipped:\newline $x_{\mathrm{final}}(t) = \operatorname{clip}(x_2(t), -1.5S, 1.5S)$.
\end{enumerate}

\paragraph{Amplitude Transform}
After signal generation, the encoder input is compressed as $x_{\mathrm{in}} = \operatorname{arsinh}(x_{\mathrm{final}}) = \ln(x_{\mathrm{final}} + \sqrt{x_{\mathrm{final}}^2 + 1})$. The decoder output is mapped back to the original scale using the inverse transform $\hat{x}_{\mathrm{out}} = \sinh(\hat{x}) = (e^{\hat{x}} - e^{-\hat{x}})/2$.

\subsubsection{Synthetic Modality Alignment Dataset}
\label{app:modality_alignment_dataset}

The synthetic modality-alignment corpus comprises general-capability and time-series-understanding examples. The two subsets are detailed below.

\paragraph{Type I: General Capability Synthesis}
The general-capability subset comprises two task families:

\begin{itemize}
    \item \textbf{Pattern Recognition (100,000 samples):} We utilize a library of 9 fundamental temporal primitives, including \textit{exponential}, \textit{logarithmic}, \textit{polynomial}, \textit{step}, \textit{random\_walk}, \textit{poisson}, \textit{linear\_up}, \textit{sinusoidal}, and \textit{linear\_down}. These primitives are combined to form multi-scale complexity:
    \begin{itemize}
        \item \textbf{Single Mode:} Direct extrapolation of one base pattern.
        \item \textbf{Composite Modes:} Stochastic combinations of two to four primitives (e.g., combining a linear trend with sinusoidal seasonality and Poisson noise).
        \item \textbf{Stochastic Perturbations:} We inject dynamic noise (periodic and pulse-based), random mutations (up to 4 points with magnitudes within $[-20, +20]$), and an 8\% probability of extreme outliers (ranging from 0.01 to 500).

\end{itemize}
    \item \textbf{Causal Inference (100,000 samples):} Multivariate sequences are generated using Directed Acyclic Graphs (DAGs) to simulate intricate $X \rightarrow Y$ dependencies. Each node in the graph represents a time-series variable, where child nodes are calculated as linear or nonlinear functions of their parent nodes' historical states, forcing the model to distinguish between simple correlation and directed causal influence.
    \item \textbf{Pattern Recognition example:} A generated history is paired with a continuation or transformation instruction; the target is sampled from the same synthetic process. These instructions define synthetic tasks rather than external contextual observations.
    \item \textbf{Example (Causal Inference):}
    \begin{quote}
    \texttt{Prompt: The 15-day historical sequence of Variable 1 is <TS\_start>31.99,...,28.74,40.1<TS\_end>, the 15-day historical sequence of Variable 2 is <TS\_start>33.7,...,33.15<TS\_end>, the future 14-day sequence of Variable 2 is <TS\_start>45.23,...,-84.54<TS\_end>, predict the future 14-day sequence of Variable 1.} \\
    \texttt{Target: Variable 1 future 14-day sequence is <TS\_start>31.59,...,130.38,160.58,160.88<TS\_end>}
    \end{quote}
\end{itemize}

\paragraph{Type II: Time-Series Understanding}
Inspired by ChatTS~\citep{xie2025chatts}, this subset maps time-series attributes to numerical sequences and corresponding natural-language descriptions:

\begin{itemize}
    \item \textbf{Feature Mapping:} Numerical sequences are first mapped to a high-dimensional attribute pool defining four core dimensions: \textit{periodicity}, \textit{trend}, \textit{local characteristics}, and \textit{noise level}.
    \item \textbf{Semantic Translation:} These attributes are converted into natural language descriptions (e.g., quantifying the slope, identifying the standard deviation of noise, and pinpointing local phase changes). To improve numerical sensitivity, the targets include segment-wise statistical descriptors, such as mean values for 32 distinct sub-intervals of the sequence.

\item \textbf{Example (Time-Series Understanding):}
\begin{quote}
\texttt{Prompt: There is a time series of length 151: [Offset: -3.3454|Scaled by: 9.2087]<TS\_start>0.7128, 0.7013, ... <TS\_end>. Please analyze the series in terms of periodicity, trend, local characteristics, and noise.} \\
\texttt{Target: The overall trend is decreasing. Local phase changes include a decrease after an upward spike. The value starts around 9.91 and ends at -0.20. No periodic fluctuations are observed. The curve is smooth with almost no noise (std $\approx$ 0.00). In terms of local characteristics, an upward spike (amplitude 5.04) occurred between points 6 and 9... [Segment-wise means]: [9.75, 10.57, ... -0.2]. Max: 30.97, Min: -0.2.}
\end{quote}
\end{itemize}


\paragraph{UTSD-1G dynamic context construction.}
\label{app:utsd_context}
The context levels, UTSD-1G windows, description rules, and normalization protocol are consolidated in Appendix~\ref{app:context_construction}, before the corresponding predicted-context and oracle-perturbation results.

\subsubsection{Forecasting Training and Evaluation Protocols}
\label{app:forecast_training_protocols}
Experiments were run on a server equipped with four NVIDIA A100-80GB GPUs, 64 CPU cores, and 512 GB of memory. In Experiment A, 12 training-based baselines use seed 2021, at most 10 epochs, and a validation patience of 3. Time-LLM and GPT4TS use per-device batch size 8 and learning rate $10^{-4}$; the other ten training-based baselines use batch size 16 and learning rate $10^{-3}$ (weight decay zero). Chronos, Timer, and S$^2$IP-LLM have separate model-specific training/inference protocols and are not assigned these shared hyperparameters. The training, validation, and test window counts are listed in Table~\ref{tab:univariate_dataset_stats}; validation selects checkpoints, and test data are held out for final reporting. For M4, training windows are sampled from the recent tail of the official historical series within frequency-specific limits; the last $H$ historical points form the validation holdout, and the official test horizon is reserved for final evaluation. The twelve archived M4 training-based baseline configurations use seed 2021, up to 10 epochs, a validation patience of 3, batch size 256, evaluation batch size 512, learning rate $10^{-3}$, and zero weight decay. Chronos, Timer, and S$^2$IP-LLM follow separate scripts rather than these shared batch-size and learning-rate settings. The main M4 comparisons use the archived aligned-tail protocol, not a sliding-window retraining protocol.

\paragraph{Independent ETTh1 context and horizon adaptations.} For the additional comparisons in Tables~\ref{tab:context_granularity} and~\ref{tab:forecast_horizon}, LLM-SFT and VQ-LLMTS-Reg are adapted for the context-detail and horizon comparisons using the configurations described below. The context-detail (L0--L4) and horizon (28, 56, 84, 112) studies use independently trained variants, including separate 28-step runs with different context inputs. To match the main-table comparison, the displayed L2 and 28-step entries use their respective Experiment A values; the other displayed entries use the corresponding additional runs. All variants use the chronological train/validation/test split; 28-step experiments have 2,853 test windows, and the 56-, 84-, and 112-step variants have 2,825, 2,797, and 2,769, respectively. The LLM-SFT runs initialize from the separately pretrained pure-LLM variant based on Qwen2.5-1.5B-Instruct (without VQ vocabulary expansion), use two-GPU distributed training with batch size 8 per GPU, gradient accumulation 1, one epoch, learning rate $2\times10^{-4}$, bf16, warmup ratio 0.03, cosine schedule, and maximum sequence length 8,192. Generative inference allocates a horizon-dependent maximum number of new tokens. The VQ-LLMTS-Reg runs initialize from the same hybrid pretrained adapter, reinitialize the horizon-specific regression head, and jointly update LoRA, temporal projector, and regression head (LoRA rank 16, alpha 32, dropout 0.05; two-GPU distributed training, batch size 8 per GPU, one epoch, learning rate $2\times10^{-4}$, bf16, warmup ratio 0.03, cosine schedule, MSE regression loss). The pretrained hybrid adapter supplies compatible LoRA and temporal-projector weights; its language-model head is not reused. All VQ-LLMTS-Reg test windows yield complete predictions. Each forecast is inverse-transformed from instance-normalized space using statistics of its history before MAE/MSE are computed in globally standardized space. These run-specific hyperparameters do not necessarily apply to the earlier VQ-LLMTS row or the other baselines.

\subsection{RVQ Framework and Experiments}
\label{RVQ_Experiments}
The commitment-loss weight in the Stage I RVQ-VAE objective is $\beta=0.25$.
To eliminate the ``checkerboard artifacts'' often caused by transposed convolutions, we employ a ``Nearest Neighbor Upsampling + Smooth Convolution'' strategy, ensuring high-fidelity signal reconstruction.

The residual block implements the following update:
\begin{equation}
    z_{l+1} = z_{l} + \mathcal{F}(z_{l}, W_{l})
\end{equation}
where $\mathcal{F}$ denotes the nonlinear transformation (LayerNorm and GELU activation), and $W_{l}$ represents the learnable parameters. 

We replicate boundary values before encoding, as defined in equation~(\ref{padding}). After decoding, center-cropping removes the padded positions and restores the original sequence length $L$:
\begin{equation} \label{padding}
        x_{\mathrm{pad}} = [\underbrace{x_{1},\dots,x_{1}}_{P}, x_{1},\dots,x_{L}, \underbrace{x_{L},\dots,x_{L}}_{P}]
\end{equation}

\begin{equation} \label{cropping}
    \hat{x} = 
    \hat{x}_{\mathrm{pad}}[P:P+L]
\end{equation}

The primary reconstruction objective is to minimize the distance between the original and reconstructed signals, defined as:
\begin{equation}
    \operatorname*{argmin}_{E,D,\mathcal{Q}} \| x - \hat{x} \|_2^{2} \label{reconstr_loss}
\end{equation}

\subsubsection{EMA Codebook Updates}
\label{app:EMA}

We implement a quantizer dropout strategy during training, which compels the model to distribute information across all hierarchical levels and fosters the learning of robust, multi-resolution representations. Furthermore, to mitigate training instability and codebook collapse---common pitfalls of Straight-Through Estimators (STE)---we update each codebook $\mathcal{Q}_i$ via an Exponential Moving Average (EMA) mechanism, with $K$ entries per codebook as defined in the main text.

For each level $i\in\{1,\ldots,I\}$ and codebook entry $n\in\{1,\ldots,K\}$, we maintain exponentially weighted assignment counts $N_{i,n}$ and sums of assigned residual vectors $M_{i,n}$. Given the hard assignments in a batch, these statistics are updated as follows:
\begin{equation}
\begin{aligned}
N_{i,n}^{(t)} &= \gamma N_{i,n}^{(t-1)} + (1-\gamma) \sum_{b=1}^{B} \mathbb{1}[k_{i,b}=n],\\
M_{i,n}^{(t)} &= \gamma M_{i,n}^{(t-1)} + (1-\gamma) \sum_{b=1}^{B} r_{i,b}\,\mathbb{1}[k_{i,b}=n].
\end{aligned}
\end{equation}
where $\gamma\in[0,1]$ is the decay rate, $B$ counts the residual vectors in the batch, $r_{i,b}$ is the residual at level $i$ for vector $b$, and $k_{i,b}$ is its selected entry index. Subsequently, each codebook entry is updated by $q_{i,n}=M_{i,n}/N_{i,n}$ for nonzero $N_{i,n}$. The moving averages smooth changes in codebook assignments between training steps.

\subsubsection{Detailed Experimental Results and Ablations}
\label{app:ablation_details}

We evaluate the contribution of augmentation, architecture, training stabilization, and amplitude scaling to VQ encoder--decoder reconstruction. These ablations use their respective reconstruction datasets and protocols; their reported errors should not be equated with the independently specified 100,000-train/10,000-test comparator in Appendix~\ref{app:reconstruction_comparators} or with the retail reconstruction evaluation in Appendix~\ref{app:reconstruction}. The forecasting comparisons of the no-VQ control and VQ prediction heads are reported in Tables~\ref{tab:univariate_forecast_full} and~\ref{tab:m4_benchmark_full}.

\begin{itemize}
    \item \textbf{Baseline:} A vanilla VQ-VAE model. It employs a standard encoder-decoder architecture with a single codebook. No specialized temporal augmentations or scale-handling mechanisms are applied.
    
    \item \textbf{Group A (+Augmentation):} Adds \textit{Data Augmentation} strategies, including Multi-level Noise (Gaussian white noise and harmonic frequency overlays) and Dynamic Amplitude Scaling. These augmentations increase the diversity of temporal patterns and amplitudes in the training set.
    
    \item \textbf{Group B (+Architecture):} Built upon Group A, this configuration introduces \textit{Architectural Improvements}:
    \begin{itemize}
        \item \textbf{Residual Vector Quantization (RVQ):} Uses multiple codebooks to represent signals through hierarchical residuals, improving granularity.
        \item \textbf{Pre-copy Padding:} Replicates edge values to reduce boundary artifacts during reconstruction.
    \end{itemize}
    
    \item \textbf{Group C (+Training):} Adds exponential moving average (EMA) codebook updates and a learning-rate warmup schedule to Group B.
    
    \item \textbf{Full Model:} Adds the inverse hyperbolic sine amplitude transform, $f(x)=\operatorname{arsinh}(x)=\ln(x+\sqrt{x^2+1})$, to the Group C reconstruction model.
\end{itemize}

In Table~\ref{tab:ablation_study}, successive configurations reduce reconstruction MAE from $5.13$ (baseline) to $0.21$ (Group C) and $0.03$ (full model); the final step yields an additional $85.7\%$ reduction relative to Group C.
\begin{table}[h]
    \centering
    \caption{VQ encoder--decoder reconstruction ablation. Improvement is the percentage reduction in MAE relative to the baseline; configurations are detailed in Appendix~\ref{app:ablation_details}.}
    \label{tab:ablation_study}
    \begin{tabular}{llcc}
        \toprule
        \textbf{Group} & \textbf{Included Strategies} & \textbf{MAE} & \textbf{Reduction} \\
        \midrule
        Baseline & No optimization & 5.13 & - \\
        Group A & + Data Augmentation & 2.45 & +52.2\% \\
        Group B & + Arch. Improvement (RVQ + Boundary) & 0.89 & +82.7\% \\
        Group C & + Training Opt. (EMA + Warmup) & 0.21 & +95.9\% \\
        \textbf{Full Model} & \textbf{+ Scale Optimization (Arsinh)} & \textbf{0.03} & \textbf{+99.4\%} \\
        \bottomrule
    \end{tabular}
\end{table}

Table~\ref{tab:model_architecture} compares codebook and vocabulary sizes. The two-codebook, 512-token configuration attains an MAE of $0.03$, matching the four-codebook, 1024-token configuration at the reported precision, with a smaller parameter footprint. Its nonzero-position MAE is $0.20$, compared with $0.16$ for the latter.
\begin{table}[h]
    \centering
    \caption{Reconstruction errors and qualitative resource comparison across VQ codebook configurations. The two-codebook, 512-token configuration is highlighted as a compact choice; it does not achieve the lowest MAE-NZ.}
    \label{tab:model_architecture}
    \begin{tabular}{lcccc}
        \toprule
        \textbf{Model Configuration} & \textbf{MAE} & \textbf{MAE-NZ} & \textbf{Params} & \textbf{Efficiency} \\
        \midrule
        4 Codebooks + 1024 Tokens & 0.03 & \textbf{0.16} & Large & Medium \\
        2 Codebooks + 1024 Tokens & 0.07 & 0.43 & Medium & High \\
        2 Codebooks + 2048 Tokens & 0.07 & 0.41 & Large & Medium \\
        2 Codebooks + 512 Tokens & \textbf{0.03} & 0.20 & \textbf{Small} & \textbf{High} \\
        2 Codebooks + 256 Tokens & 0.09 & 0.57 & Small & High \\
        \bottomrule
    \end{tabular}
\end{table}

\subsubsection{Configuration of Patch Size and Sequence Generalization}
\label{app:patch_size_details}

The reported encoder configuration uses an effective temporal downsampling factor $P=1$ (unit stride across the temporal encoder). Each time step is therefore represented by one patch and $I$ codebook tokens, where $I$ is the number of codebooks. 

\begin{figure}[htbp]
    \centering
    \includegraphics[width=\linewidth]{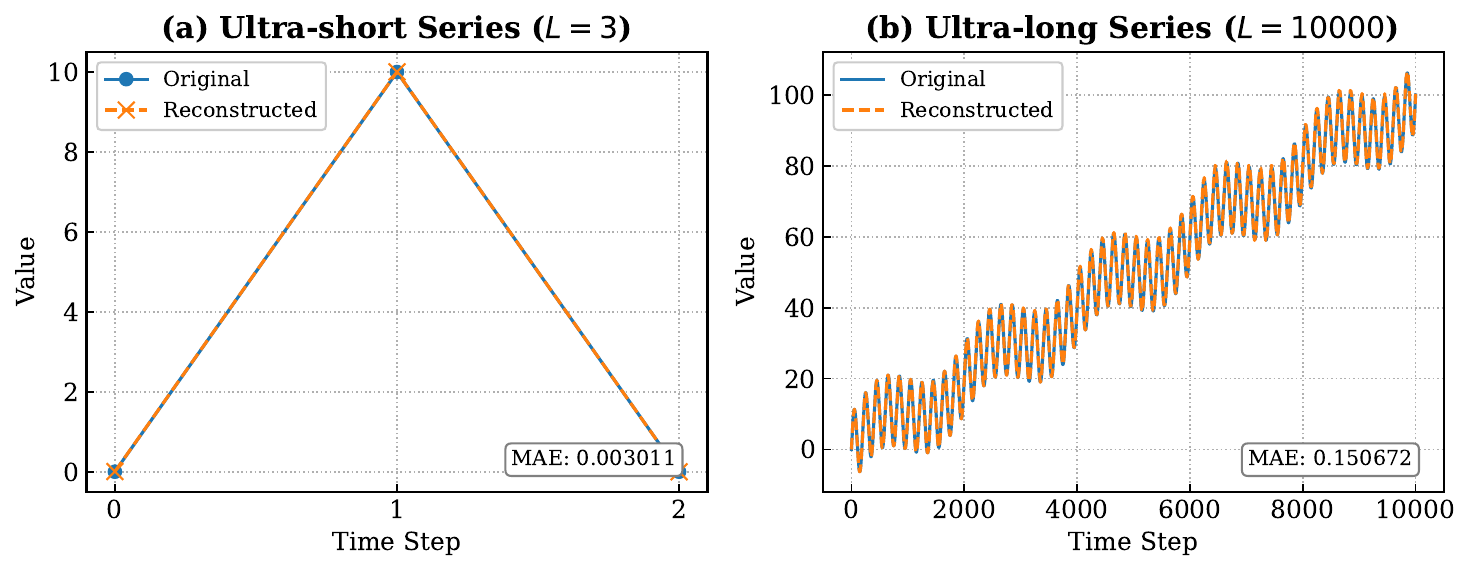}
    \caption{Reconstruction examples at sequence lengths $L=3$ (a) and $L=10{,}000$ (b). Mean absolute error (MAE) is reported within each panel.}
    \label{fig:reconstruction_generalization}
\end{figure}

We justify this design choice based on the following considerations:
\begin{itemize}
    \item 	\textbf{Reconstruction Fidelity:} Larger patches reduce token count but may discard local variation; $P=1$ retains point-level information at the expense of longer token sequences.
    
    \item 	\textbf{Suitability for Short-Sequence Prediction:} Point-wise tokenization preserves individual observations when only a short history is available, such as for intermittent demand.
    
    \item 	\textbf{Generalization to Arbitrary Lengths:} Although the VQ-VAE codebook is trained on fixed-length sequences, point-wise encoding can be applied to inputs of different lengths. Figure~\ref{fig:reconstruction_generalization} illustrates reconstruction for two lengths:
    \begin{itemize}
        \item \textbf{Short sequence ($L=3$):} Reconstruction from a three-point input.
        \item \textbf{Long sequence ($L=10{,}000$):} Reconstruction of a 10,000-point input.
    \end{itemize}
\end{itemize}

\subsection{VQ Encoder-Decoder Reconstruction Evaluation}
\label{app:reconstruction}

We assess reconstruction fidelity of the synthetically trained RVQ-VAE on daily sales data from an anonymized online grocery retailer ($10{,}000$ sequences of length $35$). We report MAE between the input $x$ and reconstruction $\hat{x}$, as well as zero-masked MAE (MAE-NZ) over nonzero target positions; definitions appear in Appendix~\ref{app:forecast_metrics}.

Table~\ref{tab:scale_optimization} compares numerical ranges with and without inverse hyperbolic sine (arsinh) amplitude compression. The arsinh configuration yields an MAE of $0.03$; the effects of codebook and vocabulary size are reported separately in Table~\ref{tab:model_architecture}.

\begin{table}[h]
    \centering
    \caption{Reconstruction error under different input ranges and amplitude transforms. Improvement is the MAE reduction relative to the first untransformed configuration.}
    \label{tab:scale_optimization}
    \begin{tabular}{lcccc}
        \toprule
        \textbf{Method} & \textbf{Mapped Range} & \textbf{Representable Range} & \textbf{MAE} & \textbf{vs. first row} \\
        \midrule
        Base (No Opt.) & $-100 \sim 100$ & $\pm 10^2$ & 5.13 & - \\
        Base (No Opt.) & $-1000 \sim 1,000$ & $\pm 10^3$ & 1.41 & 72.5\% \\
        \textbf{Arsinh Trans.} & \boldmath{$-20 \sim 20$} & \boldmath{$\approx \pm 2 \times 10^8$} & \textbf{0.03} & \textbf{99.4\%} \\
        \bottomrule
    \end{tabular}
\end{table}

\subsection{Evaluation Metrics for Time-Series Understanding}
\label{app:eval_ts_understanding}

Time-series understanding is evaluated using lexical overlap, rule-based attribute matching, and an LLM-as-a-judge score.

\subsubsection{Objective Textual Metrics}
We use BLEU to measure $n$-gram overlap between generated descriptions and references, reporting two variants:
\begin{itemize}
    \item 	\textbf{Original BLEU:} Evaluates the complete output including numerical values.
    \item \textbf{BLEU (w/o num):} Evaluates descriptions after removing numerical tokens from both the generated and reference texts.
\end{itemize}
For a candidate description $c$ and reference $r$, BLEU is computed as
\begin{equation}
    \operatorname{BLEU}=\operatorname{BP}\exp\!\left(\sum_{n=1}^{N}w_n\log p_n\right),\qquad
    \operatorname{BP}=\begin{cases}1,& |c|>|r|,\\ \exp(1-|r|/|c|),& |c|\leq |r|,\end{cases}
\end{equation}
where $p_n$ is the clipped $n$-gram precision, $w_n$ are the $n$-gram weights with $\sum_n w_n=1$, and $|c|$ and $|r|$ are candidate and effective reference lengths. BLEU (w/o num) applies the same computation after removing numerical tokens from both the candidate and the reference; the original BLEU retains them.

\subsubsection{Domain-Specific Rule-Based Evaluation}
Because BLEU does not directly measure temporal-attribute accuracy, we additionally use rule-based attribute evaluation inspired by ChatTS~\citep{xie2025chatts}. For a set of $K$ evaluated descriptions, let $q_i\in[0,1]$ be the keyword-match score for the target temporal attributes in example $i$; then the table's Regex Keyword score is $\operatorname{RegexKeyword}=K^{-1}\sum_{i=1}^K q_i$. The keyword score depends on task-specific matching rules. The evaluation comprises:
\begin{enumerate}
    \item 	\textbf{Block-wise Localization:} Identifying specific segments of the response describing 	\textit{trend}, 	\textit{periodicity}, and \textit{residual noise} using predefined keywords.
    \item 	\textbf{Qualitative Evaluation:} Assessing the correctness of categorical descriptions (e.g., "upward trend", "sinusoidal oscillation") via keyword matching.
\item \textbf{Quantitative Numerical Score:} Numerical features (e.g., amplitude, mean, standard deviation) are extracted using regular expressions. To keep the relative-error score defined when a target is zero, we use a denominator floor of $10^{-6}$:
    \begin{equation}
        Score = \max\left(0, \min\left(1, 1 - \left| \frac{V_{output} - V_{target}}{\max(|V_{target}|,10^{-6})} \right| \right)\right).
    \end{equation}
When $V_{target}=0$, the denominator is set to $10^{-6}$; deviations of at least $10^{-6}$ then receive a score of zero. If regular-expression extraction fails for an evaluated numerical attribute, that attribute receives a score of zero and remains in the average over evaluated numerical attributes. The denominator floor is specific to this evaluation rather than prescribed by ChatTS.
\end{enumerate}

\subsubsection{LLM-as-a-Judge}
GPT-5.4 assesses each generated description against the reference and ground-truth metadata on a 100-point rubric comprising six dimensions.

\begin{itemize}
    \item 	\textbf{Trend Accuracy (20 pts):} Correct identification of overall direction (e.g., rising, falling, stable).
    \item 	\textbf{Periodicity Accuracy (20 pts):} Precision in describing cycle length, amplitude, and waveform.
    \item 	\textbf{Local Characteristics (20 pts):} Accuracy of local features such as peaks, valleys, and change points.
    \item 	\textbf{Noise Level (10 pts):} Correct qualitative description of variance and stochasticity.
    \item 	\textbf{Statistical Features (20 pts):} Accuracy in describing mean, standard deviation, maximum, and minimum values.
    \item 	\textbf{Numerical Precision (10 pts):} Overall exactness of key figures provided in the text.
\end{itemize}

For each example $i$, the reported LLM-Judge score combines the six rubric subscores as $J_i=J_{i,\mathrm{trend}}+J_{i,\mathrm{period}}+J_{i,\mathrm{local}}+J_{i,\mathrm{noise}}+J_{i,\mathrm{stats}}+J_{i,\mathrm{numeric}}$ (maximum $20+20+20+10+20+10=100$); the result in the table is $K^{-1}\sum_{i=1}^K J_i$. The individual subscores are assigned by the judge using the rubric rather than computed by a deterministic analytic formula.

The evaluation prompt is:

\begin{quote}
\small
	\texttt{
You are a time series analysis expert. Please evaluate the quality of the model's description of the time series by comparing it with the ground truth description. \\
\\
Original time series data (length \{len(timeseries)\}): \\
\{timeseries\} \\
\\
Ground truth description: \\
\{target\_description\} \\
\\
Model's description: \\
\{model\_description\} \\
\\
Evaluation criteria (100 points total): \\
1. Trend accuracy (20 points): Does the description correctly identify the overall trend (rising, falling, stable, etc.)? \\
2. Periodicity accuracy (20 points): Does the description correctly describe periodic patterns (cycle length, amplitude, waveform)? \\
3. Local characteristics accuracy (20 points): Does the description correctly identify local features (peaks, valleys, change points)? \\
4. Noise description accuracy (10 points): Is the noise level correctly described? \\
5. Statistics accuracy (20 points): Are the statistical features correctly described (mean, std, max, min)? \\
6. Numerical accuracy (10 points): Are key numerical values accurate? \\
\\
Output format (JSON only, no additional text): \\
\{ \\
  "trend\_score": int, "trend\_reasoning": str, \\
  "periodicity\_score": int, "periodicity\_reasoning": str, \\
  "local\_features\_score": int, "local\_features\_reasoning": str, \\
  "noise\_score": int, "noise\_reasoning": str, \\
  "statistics\_score": int, "statistics\_reasoning": str, \\
  "numerical\_score": int, "numerical\_reasoning": str, \\
  "total\_score": int \\
\} \\
\\
Requirements: \\
1. Each sub-score must be an integer between 0 and the maximum stated for its dimension; the total score must be between 0 and 100 \\
2. Sum of all sub-scores must equal the total score \\
3. Provide specific reasoning for each aspect \\
4. Output JSON only, no other content
}
\end{quote}

Together, the lexical, rule-based, and judge-based scores assess complementary aspects of descriptive accuracy.

\subsection{Point-Forecasting Evaluation Metrics}
\label{app:forecast_metrics}

For Experiment A, let $y_{i,t}$ and $\hat y_{i,t}$ denote the observed and point-forecast values at evaluated time step $t$ in series $i$, and let $N$ be the total number of evaluated points. The table reports the mean absolute error and mean squared error in standardized space:
\begin{equation}
    \operatorname{MAE}=\frac{1}{N}\sum_{i,t}|y_{i,t}-\hat y_{i,t}|,\qquad
    \operatorname{MSE}=\frac{1}{N}\sum_{i,t}(y_{i,t}-\hat y_{i,t})^2.
\end{equation}
The same definitions apply to the ETTh1 horizon and forecast-period context-detail comparisons in Appendix~\ref{app:additional_experiments}. Reconstruction MAE in Appendix~\ref{app:reconstruction} uses original versus reconstructed values in place of forecast versus target values; MAE-NZ averages absolute error only over the nonzero target positions $\mathcal N$, namely $\operatorname{MAE\text{-}NZ}=|\mathcal N|^{-1}\sum_{(i,t)\in\mathcal N}|y_{i,t}-\hat y_{i,t}|$ when $\mathcal N$ is nonempty.

Experiment B uses the native M4 per-series seasonal frequency $m_i$ and forecast horizon $H_i$. For series $i$ with training observations $y_{i,1:T_i}$, forecasts $\hat y_{i,T_i+1:T_i+H_i}$, and a seasonal-naive scaling denominator, the scores are
\begin{equation}
\begin{aligned}
    \operatorname{sMAPE}_i &= \frac{200}{H_i}\sum_{h=1}^{H_i}
      \frac{|y_{i,T_i+h}-\hat y_{i,T_i+h}|}{|y_{i,T_i+h}|+|\hat y_{i,T_i+h}|},\\
    \operatorname{MASE}_i &= \frac{H_i^{-1}\sum_{h=1}^{H_i}|y_{i,T_i+h}-\hat y_{i,T_i+h}|}
      {\max\!\left((T_i-m_i)^{-1}\sum_{t=m_i+1}^{T_i}|y_{i,t}-y_{i,t-m_i}|,\,10^{-8}\right)}.
\end{aligned}
\end{equation}
The sMAPE summand is set to zero when both numerator and denominator vanish. In our M4 evaluation implementation, the seasonal-naive MASE scaling denominator is floored at $10^{-8}$ to avoid division by zero. Within a group $g$, reported $\operatorname{sMAPE}_g$ and $\operatorname{MASE}_g$ aggregate the corresponding per-series scores. If $\operatorname{sMAPE}^{\mathrm{N2}}_g$ and $\operatorname{MASE}^{\mathrm{N2}}_g$ denote the M4 Naive2 reference scores, the overall weighted average is
\begin{equation}
    \operatorname{OWA}_g=\tfrac12\left(
      \frac{\operatorname{sMAPE}_g}{\operatorname{sMAPE}^{\mathrm{N2}}_g}+
      \frac{\operatorname{MASE}_g}{\operatorname{MASE}^{\mathrm{N2}}_g}\right).
\end{equation}
For the weighted-average column, sMAPE and MASE group means are weighted by the number of series in each M4 group. Weighted-average OWA is the corresponding series-count-weighted mean of the six group-level OWA scores. Lower values indicate better forecasts for all reported forecasting metrics.

\subsection{Benchmark Dataset Statistics}
\label{app:full_benchmark_results}

Tables~\ref{tab:univariate_dataset_stats} and~\ref{tab:m4_stats} summarize the Experiment A datasets (including ETT) and the M4 frequency groups, respectively. In both benchmarks, the series are globally standardized with statistics fitted on the respective training partitions. During training, each sample is additionally normalized using the mean and standard deviation of its observed input history; the same history-only transformation is used for validation and test samples, so target observations do not determine the scaling parameters. The complete forecasting comparisons appear in main-paper Tables~\ref{tab:univariate_forecast} and~\ref{tab:m4_benchmark}. All original results are retained alongside TOTEM, ChatTime, and leakage-free configurations. Time-LLM, ChatTime, and the original Qwen configurations receive oracle L2 descriptions and are listed in a separate panel. Red/blue rankings are computed within each panel, not across different future-information regimes.

\begin{table}[htbp]
    \centering
    \caption{Experiment A dataset statistics and configurations. Train, Validation, and Test give the numbers of forecasting windows; history length is 96 and the evaluation horizon is fixed at 28.}
    \label{tab:univariate_dataset_stats}
    \small
    \begin{tabular}{lcccccccc}
        \toprule
        \textbf{Dataset} & \textbf{Freq.} & \textbf{Rows} & \textbf{Channels} & \textbf{Target} & \textbf{Split} & \textbf{Train} & \textbf{Val.} & \textbf{Test} \\
        \midrule
        ETTh1  & 1h  & 17{,}420 & 7   & OT       & ETT official & 8{,}517  & 2{,}853  & 2{,}853 \\
        ETTh2  & 1h  & 17{,}420 & 7   & OT       & ETT official & 8{,}517  & 2{,}853  & 2{,}853 \\
        ETTm1  & 15m & 69{,}680 & 7   & OT       & ETT official & 34{,}437 & 11{,}493 & 11{,}493 \\
        ETTm2  & 15m & 69{,}680 & 7   & OT       & ETT official & 34{,}437 & 11{,}493 & 11{,}493 \\
        Weather    & 10m & 52{,}696 & 21  & OT       & 70/10/20     & 36{,}764 & 5{,}242  & 10{,}513 \\
        Electricity & 1h & 26{,}304 & 321 & 156      & 70/10/20     & 18{,}289 & 2{,}604  & 5{,}234 \\
        Traffic     & 1h & 17{,}544 & 862 & 260      & 70/10/20     & 12{,}157 & 1{,}728  & 3{,}482 \\
        ILI         & 1w & 966      & 7   & ILITOTAL & 70/10/20     & 553     & 69      & 167 \\
        \bottomrule
    \end{tabular}
\end{table}

\begin{table}[htbp]
    \centering
    \caption{Statistics of the M4 native univariate benchmark (Experiment B). Each sample is an independent univariate series, following the official M4 protocol with sMAPE, MASE, and OWA as the evaluation metrics.}
    \label{tab:m4_stats}
    \small
    \begin{tabular}{lccccc}
        \toprule
        \textbf{Group} & \textbf{Freq.} & \textbf{Series} & \textbf{History length (min/med/max)} & \textbf{Input} & \textbf{Test horizon} \\
        \midrule
        Yearly    & Year    & 23{,}000 & 13 / 29 / 835   & 12 & 6  \\
        Quarterly & Quarter & 24{,}000 & 16 / 88 / 866   & 16 & 8  \\
        Monthly   & Month   & 48{,}000 & 42 / 202 / 2{,}794 & 36 & 18 \\
        Weekly    & Week    & 359      & 80 / 934 / 2{,}597 & 26 & 13 \\
        Daily     & Day     & 4{,}227  & 93 / 2{,}940 / 9{,}919 & 28 & 14 \\
        Hourly    & Hour    & 414      & 700 / 960 / 960 & 96 & 48 \\
        \midrule
        Total     & ---     & 100{,}000 & --- & --- & --- \\
        \bottomrule
    \end{tabular}
\end{table}

\subsection{Additional Forecasting Experiments}
\label{app:additional_experiments}

\subsubsection{Effect of Forecasting Horizon}
\label{app:horizon}

We evaluate VQ-LLMTS and 15 forecasting baselines on ETTh1 at output horizons of 28, 56, 84, and 112 steps, and additionally report independently trained LLM-SFT and VQ-LLMTS-Reg variants. Table~\ref{tab:forecast_horizon} reports MAE / MSE for each method and horizon. At 28 steps, the LLM-SFT and VQ-LLMTS-Reg entries use the Experiment A values. The original VQ-LLMTS is competitive at 28 steps but is outperformed by several baselines at longer horizons. Red and blue-underlined entries identify the lowest and second-lowest distinct values across all methods at each horizon and metric.

\begin{table}[!tbp]
    \centering
    \caption{ETTh1 horizon sensitivity (MAE / MSE; lower is better). The 28-step LLM-SFT and VQ-LLMTS-Reg entries match Experiment A; their longer-horizon entries are from independently trained variants with the original combined context. The VQ-LLMTS row and the 15 baseline rows come from the previously reported horizon study. Red and blue-underlined values denote the lowest and second-lowest distinct scores across all 18 methods for each horizon and metric; ties at the displayed precision share a rank.}
    \label{tab:forecast_horizon}
    \scriptsize
    \setlength{\tabcolsep}{3pt}
    \renewcommand{\arraystretch}{0.94}
    \begin{tabular}{lcccc}
        \toprule
        \textbf{Method} & \textbf{Horizon 28} & \textbf{Horizon 56} & \textbf{Horizon 84} & \textbf{Horizon 112} \\
        & MAE / MSE & MAE / MSE & MAE / MSE & MAE / MSE \\
        \midrule
        VQ-LLMTS & 0.1180 / 0.0243 & 0.1689 / 0.0551 & 0.2082 / 0.0818 & 0.2297 / 0.0893 \\
        Time-LLM & 0.1228 / 0.0258 & 0.1644 / 0.0465 & 0.1794 / 0.0556 & 0.1944 / 0.0641 \\
        GPT4TS & \textcolor{blue}{\underline{0.1158}} / \textcolor{blue}{\underline{0.0235}} & 0.1593 / \textcolor{blue}{\underline{0.0430}} & 0.1779 / 0.0542 & 0.1927 / 0.0625 \\
        DLinear & 0.1209 / 0.0254 & 0.1681 / 0.0506 & 0.1803 / 0.0591 & 0.1891 / 0.0627 \\
        PatchTST & 0.1187 / 0.0247 & \textcolor{blue}{\underline{0.1581}} / \textcolor{blue}{\underline{0.0430}} & \textcolor{blue}{\underline{0.1746}} / 0.0535 & 0.1868 / 0.0611 \\
        TimesNet & 0.1216 / 0.0257 & 0.1622 / 0.0445 & 0.1783 / 0.0548 & 0.1885 / 0.0616 \\
        FEDformer & 0.1323 / 0.0287 & 0.1743 / 0.0486 & 0.1808 / 0.0556 & 0.1981 / 0.0643 \\
        Autoformer & 0.1764 / 0.0504 & 0.2078 / 0.0695 & 0.2086 / 0.0712 & 0.2292 / 0.0824 \\
        Nonstat. & 0.1300 / 0.0296 & 0.1728 / 0.0518 & 0.1929 / 0.0644 & 0.1884 / 0.0609 \\
        ETSformer & 0.1497 / 0.0365 & 0.2929 / 0.1235 & 0.4986 / 0.3114 & 0.3866 / 0.2035 \\
        LightTS & 0.1307 / 0.0311 & 0.1670 / 0.0482 & 0.2121 / 0.0781 & 0.2090 / 0.0775 \\
        Informer & 0.2312 / 0.0834 & 0.3904 / 0.2054 & 0.3590 / 0.1806 & 0.4865 / 0.3092 \\
        Reformer & 0.2387 / 0.0916 & 0.4105 / 0.2396 & 0.4527 / 0.2747 & 0.5176 / 0.3491 \\
        Chronos & 0.1464 / 0.0375 & 0.3074 / 0.1477 & 0.2050 / 0.0745 & 0.3443 / 0.1792 \\
        Timer & 0.1692 / 0.0465 & 0.1863 / 0.0577 & 0.1952 / 0.0645 & 0.2030 / 0.0694 \\
        S$^2$IP-LLM & 0.1165 / 0.0237 & 0.1611 / 0.0447 & 0.1752 / \textcolor{blue}{\underline{0.0531}} & \textcolor{blue}{\underline{0.1845}} / \textcolor{blue}{\underline{0.0581}} \\
        \midrule
        LLM-SFT & 0.1593 / 0.0452 & 0.1737 / 0.0529 & 0.1831 / 0.0571 & 0.2339 / 0.0858 \\
        VQ-LLMTS-Reg & \textcolor{red}{0.1087} / \textcolor{red}{0.0201} & \textcolor{red}{0.1363} / \textcolor{red}{0.0323} & \textcolor{red}{0.1580} / \textcolor{red}{0.0443} & \textcolor{red}{0.1662} / \textcolor{red}{0.0475} \\
        \bottomrule
    \end{tabular}
\end{table}

\subsubsection{Effect of Forecast-Period Context Detail}
\label{app:granularity}

The context-level notation is defined at the beginning of this appendix. Here, we illustrate those levels with a single 28-step ETTh1 test window and compare their oracle-text forecasts. L4 does not disclose numerical target values, but does reveal the indices of future extrema. Every level retains the same history-derived context, beginning ``History-derived context: the full lookback shows a broadly stable level.'' The following excerpts reproduce its generated future-derived text; each level adds to the previous one:
\begin{description}
    \item[L0.] No future-derived context (history-derived context only).
    \item[L1.] ``Future-derived context: the forecast horizon fell overall.''
    \item[L2.] ``Future-derived context: the forecast horizon fell overall, with noticeable fluctuations. The minimum occurred late in the horizon; the maximum occurred midway in the horizon.''
    \item[L3.] L2 plus ``The average level from the early to middle third rose; from the middle to late third it fell.''
    \item[L4.] L3 plus ``Across six consecutive equal-length segments, their mean levels relative to the horizon average are below, below, above, above, near, well below. Their within-segment directions are stayed near the same level, stayed near the same level, rose, stayed near the same level, fell, stayed near the same level. The minimum is at forecast position 28; the maximum is at forecast position 15.''
\end{description}
These excerpts are part of the qualitative prompt, not a numerical target sequence. At evaluation time, the L1--L4 descriptions are generated from the observed forecast window and supplied as qualitative inputs without exposing the target-value sequence. Table~\ref{tab:context_granularity} compares VQ-LLMTS with independently trained LLM-SFT and VQ-LLMTS-Reg variants at each level. The original VQ-LLMTS result decreases in MSE from $0.0354$ to $0.0198$ (44.1\%) and in MAE from $0.1356$ to $0.1065$ (21.5\%) between L0 and L4. The additional LLM-SFT and VQ-LLMTS-Reg results also improve with more detailed descriptions, with VQ-LLMTS-Reg showing the largest change from L0 to L4 (MAE $0.1306$ to $0.0886$). The L2 entries use the Experiment A values for direct comparison. These comparisons illustrate sensitivity to target-derived text within a privileged-information setting, not history-only forecasting performance or a fully input-matched causal estimate of text utilization.

\begin{table}[!tbp]
    \centering
    \caption{ETTh1 forecast-period context detail (MAE / MSE; lower is better). L0 has no future-derived description; L1--L4 use descriptions derived from the target window but omit its numerical values. The previously reported VQ-LLMTS series is shown alongside independently trained LLM-SFT and VQ-LLMTS-Reg variants. The L2 entries use the Experiment A results for direct comparison. Red and blue-underlined values denote the lowest and second-lowest MAE and MSE across the three models at each context level.}
    \label{tab:context_granularity}
    \scriptsize
    \setlength{\tabcolsep}{3pt}
    \renewcommand{\arraystretch}{0.94}
    \resizebox{\textwidth}{!}{%
    \begin{tabular}{clccc}
        \toprule
        \textbf{Level} & \textbf{Future-derived context} & \textbf{LLM-SFT} & \textbf{VQ-LLMTS} & \textbf{VQ-LLMTS-Reg} \\
        & & MAE / MSE & MAE / MSE & MAE / MSE \\
        \midrule
        L0 & None & 0.1642 / 0.0480 & \textcolor{blue}{\underline{0.1356}} / \textcolor{blue}{\underline{0.0354}} & \textcolor{red}{0.1306} / \textcolor{red}{0.0306} \\
        L1 & Overall direction only & 0.1609 / 0.0455 & \textcolor{blue}{\underline{0.1269}} / \textcolor{blue}{\underline{0.0322}} & \textcolor{red}{0.1199} / \textcolor{red}{0.0253} \\
        L2 & Direction, shape, and extrema positions & 0.1593 / 0.0452 & \textcolor{blue}{\underline{0.1180}} / \textcolor{blue}{\underline{0.0243}} & \textcolor{red}{0.1087} / \textcolor{red}{0.0201} \\
        L3 & L2 plus early/middle/late level shifts & 0.1557 / 0.0433 & \textcolor{blue}{\underline{0.1129}} / \textcolor{blue}{\underline{0.0232}} & \textcolor{red}{0.1023} / \textcolor{red}{0.0181} \\
        L4 & Six-segment qualitative levels/directions; exact extremum indices & 0.1535 / 0.0427 & \textcolor{blue}{\underline{0.1065}} / \textcolor{blue}{\underline{0.0198}} & \textcolor{red}{0.0886} / \textcolor{red}{0.0137} \\
        \bottomrule
    \end{tabular}%
    }
\end{table}

\subsection{CiK Evaluation Metrics}
\label{app:cik_metrics}

Table~\ref{tab:cik_dataset_stats} illustrates CiK context types and representative scenarios; it does not enumerate individual tasks.
\begin{table}[htbp]
    \centering
    \caption{Qualitative overview of context types and task scenarios in the Context is Key (CiK) benchmark~\citep{williams2025cik}. The categories are non-exclusive and are illustrative, not an exhaustive task-by-task inventory. The official benchmark contains 71 task definitions and 355 test instances.}
    \label{tab:cik_dataset_stats}
    \small
    \begin{tabularx}{\textwidth}{>{\raggedright\arraybackslash}p{1.9cm}>{\raggedright\arraybackslash}p{2.3cm}>{\raggedright\arraybackslash}X>{\raggedright\arraybackslash}p{1.6cm}}
        \toprule
        \textbf{Context type} & \textbf{How context is used} & \textbf{Illustrative scenarios} & \textbf{Task / test count} \\
        \midrule
        Historical & Retrieve or reason over information from before the forecast origin & Historical events and patterns; causal effects and confounders in narrative history; target localization by analogy. & -- \\
        \midrule
        Future & Apply information or constraints relevant to the forecast period & Electricity and traffic changes; news-informed forecasts; ATM cash/closure scenarios; sensor maintenance and value constraints; regional unemployment forecasts. & -- \\
        \midrule
        Intemporal & Use background knowledge not anchored solely to a past/future time point & Solar irradiance from location, zenith, or cloud conditions; traffic with holiday context; speed/pressure relationships; causal and analogy reasoning. & -- \\
        \midrule
        \textbf{Whole benchmark} & Forecast using essential textual information & The benchmark spans instruction following, context/memory retrieval, and analogy, deduction, mathematical, and causal reasoning. & \textbf{71 / 355} \\
        \bottomrule
    \end{tabularx}
\end{table}

Table~\ref{tab:cik_benchmark} reports capped Reweighted CRPS (RCRPS), overall CRPS, RoI CRPS, Non-RoI CRPS, and Constraint CRPS. We define these metrics and the finite-sample CRPS estimator below. Let $\widetilde{X}$ be a predictive distribution and $x$ the realized value. The Continuous Ranked Probability Score (CRPS) is
\begin{equation}
    \text{CRPS}(\widetilde{X}, x) = \mathbb{E}_{X \sim \widetilde{X}} |X - x| - \tfrac{1}{2} \mathbb{E}_{X, X' \sim \widetilde{X}} |X - X'|.
\end{equation}
For a forecast horizon $F$, let $\mathcal{I}\subseteq F$ be the time steps designated as the region of interest (RoI) by the task context, and let $F\setminus\mathcal{I}$ be the Non-RoI steps. RoI CRPS and Non-RoI CRPS are the mean per-step CRPS over the corresponding subsets:
\begin{equation}
    \text{CRPS}_{\mathrm{RoI}} = \frac{1}{|\mathcal{I}|}\sum_{i\in\mathcal{I}} \text{CRPS}(\widetilde{X}_i,x_i),\qquad
    \text{CRPS}_{\mathrm{Non\text{-}RoI}} = \frac{1}{|F\setminus\mathcal{I}|}\sum_{i\in F\setminus\mathcal{I}} \text{CRPS}(\widetilde{X}_i,x_i).
\end{equation}
The RCRPS balances performance inside and outside the context-specified RoI and penalizes violations of value constraints. Let $\mathcal{C}$ be the constraint set and $v_{\mathcal{C}}(\widetilde{\mathbf{X}}_F)$ the predictive distribution of the violation amount (zero denotes no violation). For instances with nonempty RoI and non-RoI regions, the score is
\begin{equation}
    \begin{aligned}
        \text{RCRPS}(\widetilde{\mathbf{X}}_F,\mathbf{x}_F) = \alpha\Bigl[&\frac{1}{2|\mathcal{I}|}\sum_{i\in\mathcal{I}}\text{CRPS}(\widetilde{X}_i,x_i)
        + \frac{1}{2|F\setminus\mathcal{I}|}\sum_{i\in F\setminus\mathcal{I}}\text{CRPS}(\widetilde{X}_i,x_i)\\
        &+ \beta\,\text{CRPS}\bigl(v_{\mathcal{C}}(\widetilde{\mathbf{X}}_F),0\bigr)\Bigr],
    \end{aligned}
\end{equation}
where $\beta=10$ weights constraint violations and $\alpha$ normalizes for the scale of each task~\citep{williams2025cik}. The latter is estimated from $M_{\mathrm{task}}=25$ additional instances per task that are not among the five evaluated instances per task (355 in total). It is the inverse of their mean observed forecast-window range,
\begin{equation}
    \alpha = \left[\frac{1}{M_{\mathrm{task}}}\sum_{m=1}^{M_{\mathrm{task}}}\left(\max_{i\in F}x_i^m-\min_{i\in F}x_i^m\right)\right]^{-1}.
\end{equation}
The table's constraint CRPS is the constraint penalty score $\text{CRPS}_{\mathrm{constraint}}=\text{CRPS}(v_{\mathcal{C}}(\widetilde{\mathbf{X}}_F),0)$; RCRPS includes this term weighted by $\beta$. Overall CRPS is the mean per-step CRPS over the full forecast horizon,
\begin{equation}
    \text{CRPS}_{\mathrm{overall}} = \frac{1}{|F|}\sum_{i\in F}\text{CRPS}(\widetilde{X}_i,x_i).
\end{equation}
The reported primary metric is capped RCRPS: for $K$ evaluated instances with instance-level scores $r_1,\ldots,r_K$, the reported score is $K^{-1}\sum_{k=1}^K\min(r_k,5)$. For VQ-LLMTS, the CiK evaluation pairs context-on and context-off predictions by task type, official seed, and window index across 355 instances (five per task for 71 tasks). Each instance has five sampled trajectories; the archived inference configuration uses temperature $0.8$, top-$p$ $0.95$, and base seed $2025$. These generation settings are specific to VQ-LLMTS, not all compared methods. A paired task-cluster bootstrap of the capped, officially weighted instance scores resamples 71 tasks with replacement, retaining their five paired instances per draw ($10{,}000$ replicates; NumPy generator seed $20260925$). The context-off minus context-on improvement is $0.008939$ with a 95\% percentile bootstrap interval $[-0.010408,\,0.025045]$; the interval includes zero, so the context-on improvement is not established as significant at the 95\% level. For a predictive distribution represented by $M>1$ sorted samples $x_{(1)}\leq\cdots\leq x_{(M)}$, the unbiased pairwise-difference estimator of CRPS is
\begin{equation}
    \widehat{\text{CRPS}} = \frac{1}{M}\sum_{n=1}^{M}|x_{(n)}-x| + \frac{1}{M}\sum_{n=1}^{M}x_{(n)} - \frac{2}{M(M-1)}\sum_{n=1}^{M}(n-1)x_{(n)}.
\end{equation}

\subsection{Single-Example Inference Profiling}
\label{app:inference_profiling}
We profile the Qwen2.5-1.5B-Instruct hybrid-embedding model with its trained LoRA adapter and RVQ-VAE decoder on the server described in Appendix~\ref{app:forecast_training_protocols}, with all four A100-80GB GPUs participating in inference. The script processes the first 100 CiK test prompts with batch size 1 and at most 128 generated tokens per prompt. It uses bf16 model weights, automatic device placement, the chat template, greedy next-token selection, and early stopping at EOS. The average time to first token (TTFT), including the full-prompt forward pass and first-token selection, is $0.1578\,\mathrm{s}$. The average time per output token (TPOT), computed as CUDA-synchronized decode time divided by the number of subsequently generated tokens (or zero if none are generated), is $0.0642\,\mathrm{s/token}$.

{\sloppy After loading both the RVQ-VAE and language model, the total allocated memory across visible GPUs is $3.82\,\mathrm{GB}$. The average estimated prefill overhead is $1.47\,\mathrm{GB}$, calculated as $\max(\text{summed prefill peak allocation}-\text{loaded-model allocation},0)$; it can include intermediate activations as well as KV-cache tensors and is not a direct measurement of KV-cache memory. The reported peak GPU memory is $5.50\,\mathrm{GB}$, defined as the maximum over prompts of the sum of per-device peak allocations, which need not occur simultaneously. The RVQ-VAE decoder contributes to the loaded-model memory, but the timed forward and decode loops call only the language model. Prompt-length statistics are not recorded, and these figures characterize this inference setup rather than training memory or hardware-normalized performance of other configurations.\par}

\end{document}